\documentclass[10pt,twocolumn,letterpaper]{article}

\usepackage[pagenumbers]{wacv}

\usepackage[utf8]{inputenc}
\usepackage[T1]{fontenc}
\usepackage{amsmath,amssymb,mathtools}
\usepackage{enumitem}
\usepackage{pifont}
\usepackage{xspace}
\usepackage{tikz}
\usepackage{float}
\usepackage{placeins}
\usepackage{wrapfig}
\usepackage{colortbl}
\usepackage{multirow}
\usetikzlibrary{arrows.meta,positioning,calc}

\newlength{\EventRetimeParagraphBeforeSkip}
\makeatletter
\renewcommand\paragraph{\@startsection{paragraph}{4}{\z@}%
  {\EventRetimeParagraphBeforeSkip}%
  {-1em}% keep the heading run in with the following sentence
  {\normalfont\normalsize\bfseries}}
\makeatother

\definecolor{metablue}{HTML}{0064E0}
\definecolor{metafg}{HTML}{1C2B33}
\definecolor{metabg}{HTML}{003E7D}

\newcommand{\method}{\textsc{EventRetime}\xspace}
\newcommand{\sourcevideo}{V}

\newcommand{\participants}{\mathcal{P}}
\newcommand{\dependents}{\mathcal{D}}
\newcommand{\effects}{\mathcal{F}}
\newcommand{\contextset}{\mathcal{C}}
\newcommand{\participantmask}{M^{\participants}}

\definecolor{rankonepink}{RGB}{244,143,177}
\definecolor{ranktwopink}{RGB}{252,218,229}
\newcommand{\rankone}[1]{\cellcolor{rankonepink}#1}
\newcommand{\ranktwo}[1]{\cellcolor{ranktwopink}#1}
\newcommand{\meanstd}[2]{#1\thinspace\ensuremath{\pm}\thinspace#2}

\definecolor{wacvblue}{rgb}{0.21,0.49,0.74}
\usepackage[pagebackref,breaklinks,colorlinks,allcolors=wacvblue]{hyperref}
\usepackage[capitalize,noabbrev,nameinlink]{cleveref}

\hypersetup{
  pdftitle={Generative Event Retiming: Context-Preserving Event-Time Control in Video},
  pdfauthor={Xiangbo Gao, Li Li, Yidong Huang, Bo Ni, Samyadeep Basu, Seunghyun Yoon, Tyler Derr, Xiaolei Huang, Yu Wang, Thien Huu Nguyen, Yue Zhao, Zhengzhong Tu, Franck Dernoncourt}
}

\crefname{section}{Sec.}{Secs.}
\Crefname{section}{Section}{Sections}
\crefname{table}{Tab.}{Tabs.}
\Crefname{table}{Table}{Tables}
\crefname{figure}{Fig.}{Figs.}
\Crefname{figure}{Figure}{Figures}
\crefname{appendix}{App.}{Apps.}
\Crefname{appendix}{Appendix}{Appendices}

\def\wacvPaperID{2422}
\def\confName{WACV}
\def\confYear{2027}

\title{Generative Event Retiming:\\Context-Preserving Event-Time Control in Video}

\author{%
{\normalsize Xiangbo Gao\textsuperscript{1,2}, Li Li\textsuperscript{3}, Yidong Huang\textsuperscript{4}, Bo Ni\textsuperscript{5}, Samyadeep Basu\textsuperscript{1}, Seunghyun Yoon\textsuperscript{1}, Tyler Derr\textsuperscript{5}}\\
{\normalsize Xiaolei Huang\textsuperscript{6}, Yu Wang\textsuperscript{7}, Thien Huu Nguyen\textsuperscript{8}, Yue Zhao\textsuperscript{3}, Zhengzhong Tu\textsuperscript{2}, Franck Dernoncourt\textsuperscript{1}}\\[2pt]
{\normalsize\textsuperscript{1}Adobe Research\quad\textsuperscript{2}Texas A\&M University\quad\textsuperscript{3}University of Southern California\quad\textsuperscript{4}UNC Chapel Hill}\\
{\normalsize\textsuperscript{5}Vanderbilt University\quad\textsuperscript{6}University of Missouri\quad\textsuperscript{7}University of Georgia\quad\textsuperscript{8}University of Oregon}
}

\begin{document}
\maketitle

\begin{abstract}
A generated or captured video can contain the right event at the wrong time: a reaction
comes too early, or a punch lands off the beat.  Existing editors offer rich semantic and
spatial control, but global retiming changes the entire shot and track-based motion editing
requires specifying a target trajectory.  We formulate \emph{generative event retiming}:
given a source video, a Participant mask, and a target interval, move or locally rescale the
selected event along its observed spatial path while keeping unrelated Context on the source
timeline and coherently adapting unselected Dependents and event-induced Effects.  We
introduce \method, a correspondence-conditioned source-video editor.  Because natural video
collections lack matched timing counterfactuals, our camera-aware data engine constructs
1,051 human-screened training pairs; bidirectional supervision and Dependent-mask dropout
teach the model to infer coupled content from Participant-only control.  \method injects a
compact output-to-source Residual Positional Encoding into a pretrained VACE editor.  We
also introduce \textsc{EventRetime-Syn} and \textsc{EventRetime-Real}.  Relative to the
strongest competing baseline, \method reduces Warp MAE from 5.8 to 2.1 frames on the paired track
and from 6.2 to 2.4 frames on the real track.  Compared with direct composition,
annotators prefer \method for locality in 92.5\% and overall quality in 88.8\% of judgments.
These results establish explicit event-time correspondence as an accurate and measurable
control primitive for source-video editing.
\end{abstract}

\section{Introduction}
\label{sec:intro}

Video generative models now produce high-quality clips with increasingly effective text,
image, camera, and trajectory control \cite{wan2025wan,wang2024motionctrl,jiang2025vace,yu2026sparkvsr,wu2026deltaforcing,gao2026viskoorbis}.
Yet generation is rarely the end of the creative process.  Whether footage is synthesized
or captured, creators still need to revise it around a story beat, a musical cue~\cite{sharma2026crossmodal}, or a
neighboring shot.  Recent editors can change appearance, insert or remove subjects, and
redirect motion through language, masks, and tracks
\cite{jiang2025vace,mou2024revideo,burgert2026motionv2v,lee2026editbytrack,gao2026vefxbench,gao2026pisco,chen2026vitexbench}.  These
interfaces provide rich control over \emph{what} appears and \emph{where} it moves; timing
is typically expressed indirectly through a prompt or a target trajectory.  Global speed
ramps offer direct temporal control but retime every pixel in the shot~\cite{gao2026pulse}.  We instead study
\emph{generative event retiming}: given a source video, one or more Participant masks, and
a target interval, move or locally rescale an observed event while inheriting its spatial
path and keeping unrelated content on the source timeline.

Local event retiming is not equivalent to temporal resampling inside a mask.  A user may
select one or more \emph{Participants}, but a coherent edit can also require moving
unselected \emph{Dependents}, regenerating event-induced \emph{Effects}~\cite{li2026physics}, revealing
previously occluded content, and bridging the states before and after the event.  When a
reader lowers a book, for example, the reader is a Participant, the book is a Dependent,
the moving cast shadow is an Effect, and the remaining library is \emph{Context}.  These
are event-relative roles rather than persistent foreground/background layers: Context may
itself contain motion, while an Effect may occupy only a small part of an otherwise
unchanged surface.  We therefore assign event-associated content a continuous
output-to-source event clock while Context retains the identity clock.  An equal-duration
target interval repositions the event without changing its observed rate; a different
duration creates a localized speed effect.  Both cases require the model to follow the
requested timing without leaving stale contacts, shadows, or duplicate objects behind.

Learning this transformation requires rare counterfactual pairs that preserve Context while
changing only event timing.  Our pipeline identifies event intervals and roles, separates
event from camera motion, removes original entities and stale Effects, and resynthesizes the
event from sparse retimed observations.  It then restores the camera trajectory and composites
the result into captured footage, anchoring Context to the source.  Manual screening yields
1,051 training pairs and 80 disjoint evaluation pairs.  We train in both temporal directions
and drop each Dependent mask with probability 0.8 to encourage propagation from Participants
to coupled content.  Built on VACE~\cite{jiang2025vace}, our editor injects a zero-initialized,
two-dimensional Residual Positional Encoding (RPE) of the desired output-to-source correspondence
into its condition tokens.  At inference, it needs only the source video, Participant masks,
and target timing, not the clean plates, sparse observations, or camera-canonicalized clips.

We evaluate controlled fidelity on 80 human-validated \textsc{EventRetime-Syn} pairs and
cross-source robustness on 160 requests over 80 captured Open-Sora Plan videos
\cite{lin2024opensoraplan} in \textsc{EventRetime-Real}.  Against the strongest prompt- or
motion-control baselines, \method reduces Warp MAE from 5.843 to 2.099 frames on the Syn track
and from 6.172 to 2.372 on the Real track.  Matched ablations identify explicit correspondence
and Dependent-mask dropout as key, while stress tests show greater robustness than hard mask
composition.  Although direct warping can make timing more explicit, raters prefer \method
for locality (92.5\%) and overall quality (88.8\%).
Our contributions are as follows:
\begin{itemize}[leftmargin=*,itemsep=1pt,topsep=2pt]
    \item We formulate generative event retiming as source-video editing with a compact
    event-window control, event-relative Participant/Dependent/Effect/Context roles, and a
    factorized evaluation of timing, regional fidelity, perceptual quality, and locality.
    \item We construct timing counterfactuals and introduce \method, which
    conditions VACE on an explicit event-time correspondence and learns Participant-driven
    propagation through Dependent-mask dropout.
    \item We introduce paired and captured-video benchmarks showing that explicit
    correspondence improves timing control, while generative reconstruction improves
    robustness, locality, and quality over direct composition.
\end{itemize}

\section{Related Work}
\label{sec:related}

\paragraph{Object- and Layer-Based Video Retiming.}

Classical video retiming changes the sampling of an entire clip, whereas object-aware
methods give selected content an independent clock.  Timeline Editing of Objects in Video
uses coarse mattes to support per-object slow motion, fast motion, and reversal, with
interactions restricted to source-observed locations \cite{lu2013timeline}.  Layered Neural
Rendering for Retiming People in Video learns per-person RGBA layers together with
correlated shadows, reflections, or splashes and independently resamples the resulting
layers \cite{lu2020layered}.  Editable neural scene representations similarly retime a
reconstructed dynamic layer \cite{zhang2021editable}, while motion-vectorization methods
alter the timing of recovered vector-graphics elements \cite{zhang2023motiongraphics}.
These works establish the importance of local temporal functions and are the closest
conceptual predecessors to our task.  They rely, however, on persistent layers or scene
representations, restricted object classes, or per-video optimization.  We instead seek an
amortized editor for ordinary raster video that can regenerate interactions,
disocclusions, and event-induced changes from a lightweight Participant selection.

\paragraph{Temporal Control in Video Generation.}

Generation-time temporal control schedules when content appears or changes the pace of a
newly synthesized scene.  MinT binds multiple text-described events to specified intervals,
and TempoControl guides temporal attention with concept or action visibility schedules
\cite{wu2025mindtime,schiber2026tempocontrol}.  Time Adapter controls global motion pace
through FPS and latent-frame embeddings \cite{kuklev2026timeeditable}, while
SpaceTimePilot and RetimeGS expose continuous animation time in reconstructed dynamic 3D
scenes \cite{huang2026spacetimepilot,wang2026retimegs}.  These methods demonstrate that
explicit temporal signals are more effective than relying on prompt language alone, but
they generate a new video, alter global pace, or operate on a reconstructed scene.  Our
setting instead retimes an event already observed in a source video and separately requires
unrelated content to remain on the identity timeline.

\begin{figure*}[t]
    \centering
    \includegraphics[width=0.9\textwidth]{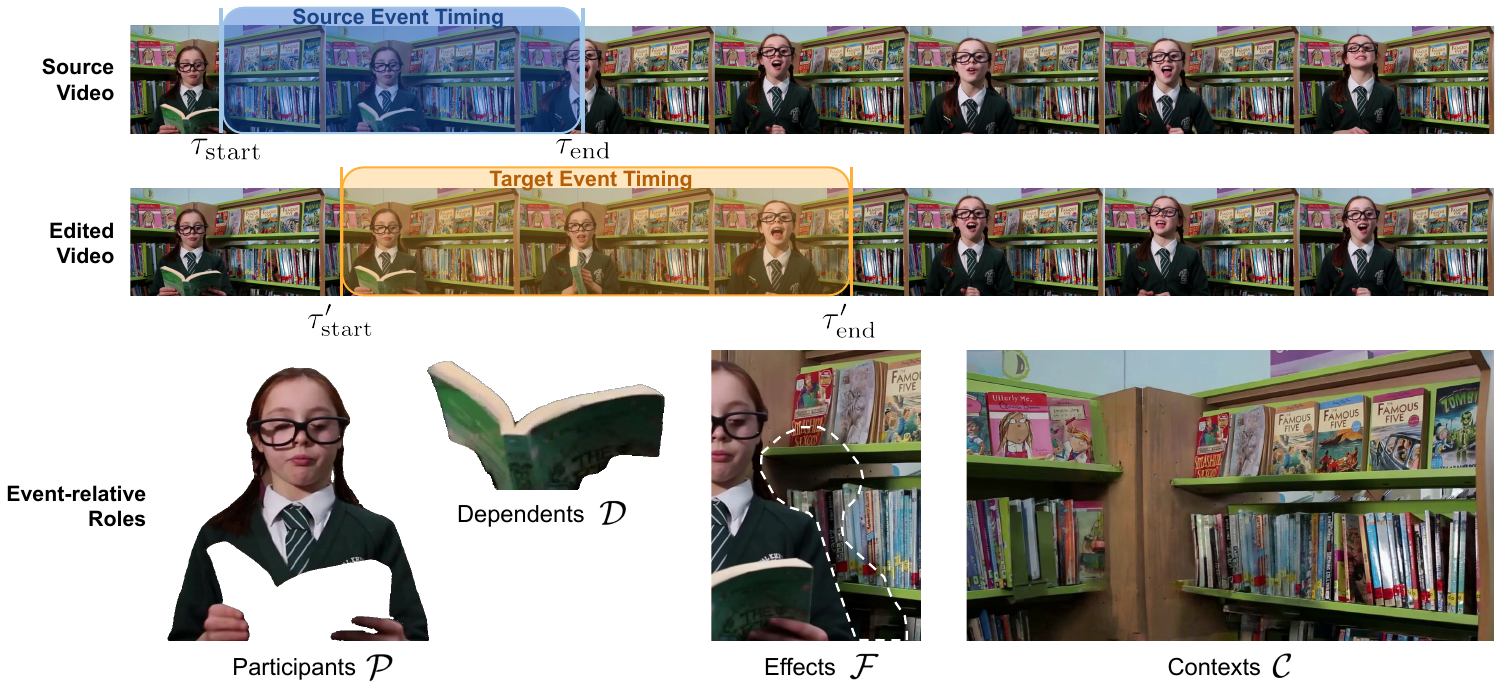}
    \vspace{-2mm}
    \caption{Task definition and event-relative roles.  The reader is the Participant, the
    book is a coupled Dependent, the moving cast shadow is an Effect, and the remaining
    library is Context.  The edit maps the observed interval
    \(\tau=[\tau_{\text{start}},\tau_{\text{end}}]\) to
    \(\tau'=[\tau'_{\text{start}},\tau'_{\text{end}}]\) while Context stays on the source timeline.}
    \label{fig:retiming_components}
\end{figure*}

\paragraph{Motion-Controlled Video Editing.}

Motion control specifies dynamics through camera poses, object trajectories, boxes, or
point tracks.  MotionCtrl separates camera and object motion; DragNUWA and
DragAnything combine appearance and language cues with interactive trajectories; and
Motion Prompting supports sparse or dense tracks
\cite{wang2024motionctrl,yin2023dragnuwa,wu2024draganything,geng2025motionprompting}.
Video-to-video methods transfer pose sequences or edit source motion through target tracks
and paths \cite{tu2024motioneditor,mou2024revideo}. MotionV2V,
demonstrates delays and accelerations through source-to-target track differences while
retaining the background timeline \cite{burgert2026motionv2v}.  Edit-by-Track, TRACE, and
Time-to-Move enable localized editing with 3D tracks, frame-aligned boxes, or animated
references \cite{lee2026editbytrack,phung2026trace,ttm}.  Unlike these trajectory interfaces,
our control inherits the observed spatial path and requires only a Participant mask and
source-to-target event window; evaluation measures event phase and identity-timeline Context.
We build on VACE's multimodal conditioning \cite{jiang2025vace}, while recent instruction-driven
systems provide open-ended editing baselines
\cite{bai2026editto,xiao2026joyai,lin2026kiwiedit,decart2025lucyedit,wei2026univideo}.
ROSE and PISCO serve as offline pair-synthesis teachers
\cite{miao2025rose,gao2026pisco}.  Built on these capabilities, \method contributes a compact
event-time correspondence, counterfactual supervision, and source-preserving evaluation.

\section{Task Definition}
\label{sec:task_definition}

\subsection{Events, Roles, and User Control}
\label{sec:formulation}

Let \(\sourcevideo=\{I_n\}_{n=0}^{N-1}\) be a source video of \(N\) frames.  Unless
otherwise specified, all temporal coordinates in the task and model formulation are
expressed in frame units.  We represent each event as
\(e_i=(\tau_i,\participants_i,\dependents_i,\effects_i)\), where
\(\tau_i=[\tau_{i,\text{start}},\tau_{i,\text{end}}]\) is its observed interval and the
remaining terms are event-relative roles:

\begin{itemize}[leftmargin=*,itemsep=1pt,topsep=2pt]
    \item \textbf{Participants} \(\participants_i\) are the one or more entities selected
    by the user as the direct target of the retiming request.
    \item \textbf{Dependents} \(\dependents_i\) are unselected entities that must change
    with the Participants to keep the event coherent.
    \item \textbf{Effects} \(\effects_i\) are localized event-induced changes---for
    example, contact deformation, displaced grass, dust, splash, or a changed shadow.
    \item \textbf{Context} \(\contextset_i\) is the rest of the scene, which should remain
    on the source timeline.
\end{itemize}

The interactive input is the source video, Participant segmentation
\(\participantmask_i\), and a target interval
\(\tau'_i=[\tau'_{i,\text{start}},\tau'_{i,\text{end}}]\).  The implemented interface can
infer the source event and interval from the selected Participants and video; the controlled
experiments provide the annotated source interval directly to isolate retiming performance.
Users do not need to segment Dependents or Effects.  Each
forward pass edits one selected event, although that event may have multiple
Participants and Dependents.

\begin{figure*}[t]
    \centering
    \includegraphics[width=0.92\textwidth]{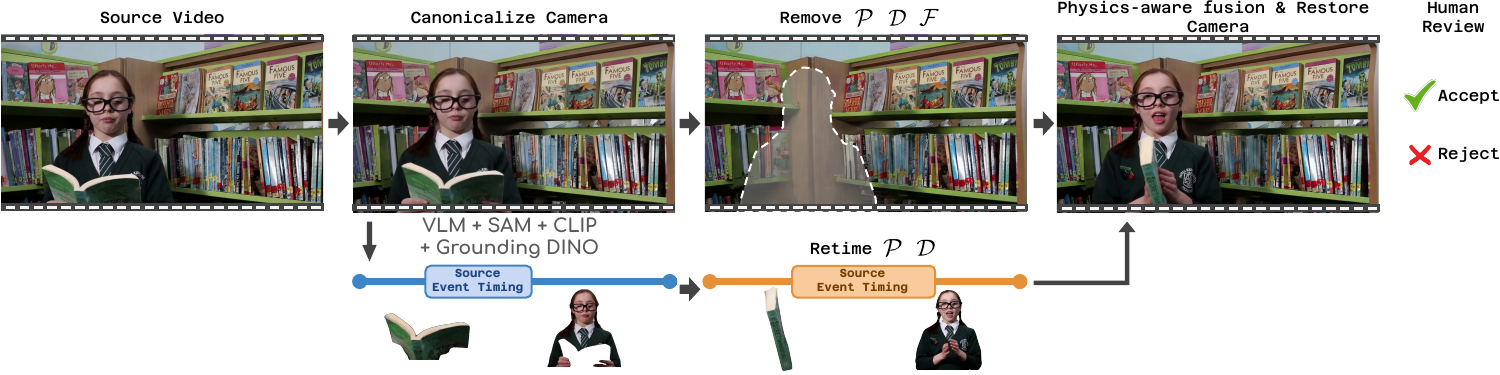}
    \vspace{-2mm}
    \caption{System overview.  Stage 1 obtains roles, intervals, tracks, and camera poses;
    Stage 2 constructs counterfactual pairs while restoring camera motion and Context; and
    Stage 3 trains the editor to propagate a Participant request to unmarked Dependents.}
    \label{fig:pipeline}
\end{figure*}

\subsection{Event-Time Correspondence}
\label{sec:event_time_correspondence}

The target start and end frames specify when the retimed event begins and ends, but not which
source-event phase generates each intervening output frame.  A coherent retiming aligns the
source and target boundaries, preserves the observed motion order, and avoids source-coordinate
jumps where the edited event meets surrounding states.  Omitting event index \(i\), we define
the output-to-source event-time correspondence \(f\) as

\begin{equation}
\begin{aligned}
f(n')&=
\begin{cases}
n' + (\tau_{\text{start}}-\tau'_{\text{start}}),
& n'<\tau'_{\text{start}},\\
\tau_{\text{start}} + \alpha(n'-\tau'_{\text{start}}),
& \tau'_{\text{start}}\leq n'\leq\tau'_{\text{end}},\\
n' + (\tau_{\text{end}}-\tau'_{\text{end}}),
& n'>\tau'_{\text{end}},
\end{cases}\\
\alpha&=\frac{\tau_{\text{end}}-\tau_{\text{start}}}
{\tau'_{\text{end}}-\tau'_{\text{start}}}.
\end{aligned}
\label{eq:warp}
\end{equation}

Here \(n'\) denotes an output-frame coordinate and \(f(n')\) denotes the corresponding
source-frame coordinate.  The construction anchors
\(f(\tau'_{\text{start}})=\tau_{\text{start}}\) and
\(f(\tau'_{\text{end}})=\tau_{\text{end}}\), and it is continuous and
order-preserving for \(\alpha>0\).  These properties provide a coherent temporal target
for synthesis rather than a collection of independently moved frames.

Crucially, \(f\) changes only event-relative content:
Participants \(\participants_i\), Dependents \(\dependents_i\), and Effects
\(\effects_i\).  Participants and inferred Dependents follow the source phases specified
by \(f\), while Effects are regenerated at the timing induced by \(f\).  Context
\(\contextset_i\) instead retains the identity correspondence \(n=n'\), so unrelated
scene content remains aligned with the source video. Whether retiming changes only the temporal position of an event or also its internal rate
depends on the relation between the source duration
\(\Delta=\tau_{\text{end}}-\tau_{\text{start}}\) and target duration
\(\Delta'=\tau'_{\text{end}}-\tau'_{\text{start}}\).

\paragraph{Event repositioning.}
When \(\Delta'=\Delta\), we have \(\alpha=1\), and \Cref{eq:warp} reduces to a
temporal translation.  The event moves earlier or later without changing its internal
rate: Participants and Dependents retain their observed motion speed, and Effects occur at
the translated event time.

\paragraph{Creative event time warping.}
When \(\Delta'\neq\Delta\), event retiming combines a temporal translation with a speed
warp.  If \(\Delta'>\Delta\), then \(\alpha<1\) and the event is slowed; if
\(\Delta'<\Delta\), then \(\alpha>1\) and it is accelerated.  Context remains on the
identity correspondence.

\section{Counterfactual Supervision Construction}
\label{sec:data_construction}

Counterfactual pairs are not naturally available: video collections rarely contain two
recordings of the same scene that preserve Context while differing only in the timing of
one event.  Constructing supervision presents two challenges.  First, synthesizing
a timing counterfactual requires recovering occluded Context, replacing stale relational
Effects, and disentangling event motion from camera motion.  Second, the resulting pair has
complete Dependent annotations during construction, whereas deployment should require only
Participant selection.  We address these issues in sequence by identifying event-associated
tracks, performing camera-aware teacher synthesis, and using each accepted pair in both
directions with Participant-driven control.

\paragraph{Event and Role Identification.}
\label{sec:mining}

We identify and annotate candidate events in OpenVidHD clips from OpenVid-1M
\cite{nan2024openvid} through a multi-stage filtering and tracking procedure.  We run the
natively multimodal \mbox{Qwen/Qwen3.6-35B-A3B} checkpoint~\cite{qwen2026qwen36modelcard}
on frames sampled at 4 fps; it proposes candidate actions, temporal intervals, and semantic
role hints for Participants and Dependents.
CLIP-based boundary refinement
snaps each surviving interval to a local visual-change profile.  GroundingDINO-base
\cite{liu2023groundingdino} grounds the proposed entities on event keyframes, and the resulting
boxes seed bidirectional SAM~2.1 Hiera-Large propagation \cite{ravi2024sam2} to obtain
per-frame tracks.
A Qwen3-VL-8B~\cite{bai2025qwen3vl} visual-support judge and deterministic filters remove
static, continuous, camera-only, vague, or unsupported proposals.  Applied to 30,000
clips, these stages retained 1,859 events from 1,295 source clips.

\paragraph{Camera-Aware Teacher Synthesis.}
\label{sec:camera}
\label{sec:synthesis}

For each accepted event, we extract an 81-frame, 2.7-second captured window
\(V_{\mathrm{real}}\) at 30 fps and sample a target interval \(\tau'\) whose rate ratio
lies in \([0.5,2.0]\) and whose endpoints remain inside the clip.  We use the mapping
\(f\) in \Cref{eq:warp} to move the event from its observed interval \(\tau\) to \(\tau'\).

We first disentangle camera and event motion using VGGT-estimated per-frame poses \cite{wang2025vggt}. We classify a window as camera-stable if adjacent rotations and camera-center displacements remain below \(2^\circ\) and \(0.05\) normalized scene units, respectively. Otherwise, ReCamMaster \cite{bai2025recammaster} rerenders the clip relative to the camera at the first event frame before editing. As required by \Cref{eq:warp}, Participants and Dependents must be retimed together.  We
extract their tracked RGB and segmentation observations and estimate depth with Depth
Anything~3 \cite{lin2025depth}.  ROSE \cite{miao2025rose} then performs side-effect-aware
foreground removal over the union of their masks, removing the original entities together
with stale Effects such as shadows, reflections, and contact deformations to recover clean
Context.

We jointly retime the Participant and Dependent observations according to \(f\), sampling
their RGB, segmentation, and depth at the corresponding source phase.  PISCO
\cite{gao2026pisco} inserts these retimed observations into the clean Context and
regenerates their associated Effects at the new event time, producing
\(V_{\mathrm{syn}}\).  Together, these two stages implement side-effect-aware event
retiming. For moving-camera clips, we restore the original camera trajectory, resegment the retimed
Participants and Dependents, and perform a second PISCO fusion into the captured source
video.  This final fusion preserves the new event timing while re-anchoring Context to
captured footage.

\paragraph{Bidirectional, Participant-Driven Supervision.}

Each counterfactual pair provides supervision in both temporal directions.  The forward
example maps the captured video \(V_{\mathrm{real}}\) to its retimed counterpart
\(V_{\mathrm{syn}}\) using \(f\).  Exchanging the input and target yields an example
from \(V_{\mathrm{syn}}\) to \(V_{\mathrm{real}}\), whose output-to-input mapping is
\(f^{-1}\).  Training on both directions augments every sampled retiming with its inverse.

Pair construction provides masks for both Participants and Dependents, whereas deployment
should require only Participant selection.  In each direction, we always retain the
Participant mask aligned with the conditioning video.  We independently retain each
Dependent mask with probability 0.2 and union the retained masks with the Participant mask.
Thus every Dependent mask is omitted with probability 0.8 even though its visual state
remains in the paired videos.  The model must infer that an unmarked but coupled entity
should follow the Participant request; Effects remain unsegmented and are supervised
implicitly by the paired target.  The resulting tuples are
\(\mathcal T_{\rightarrow}=(V_{\mathrm{real}},V_{\mathrm{syn}},f,
M^{\rightarrow}_{\mathrm{ctrl}})\) and
\(\mathcal T_{\leftarrow}=(V_{\mathrm{syn}},V_{\mathrm{real}},f^{-1},
M^{\leftarrow}_{\mathrm{ctrl}})\).

\paragraph{Curation and Dataset Summary.}

We apply the retiming pipeline to all 1,859 accepted events and manually screen the
synthesized pairs for Context consistency, plausible motion and interactions, temporal
coherence, adherence to the requested timing, and overall rendering quality.  This process
retains 1,051 pairs for training.  The 80 held-out pairs form \textsc{EventRetime-Syn}
and are disjoint from the training set at the source-clip level: no test pair shares its
source clip with any training pair.

\section{Generative Event Retiming Model}
\label{sec:method}

Section~\ref{sec:data_construction} provides forward and reverse training tuples with
correspondences \(f\) and \(f^{-1}\), respectively.  We now describe the editing model that
predicts a target video from the conditioning video, received control mask, and
output-to-input correspondence.  The same conditional operator is applied in the forward
direction at deployment.

\subsection{Correspondence-Conditioned VACE}

We instantiate \method on Wan2.2-VACE-Fun-A14B, a VACE-style conditional model built on the
two-expert Wan2.2 video diffusion transformer \cite{wan2025wan,jiang2025vace}.  We retain
VACE's pretrained video-and-mask conditioning interface and inject the event-time
correspondence into its condition tokens.

Let \(h\) denote the output-to-input correspondence: forward training and inference use
\(h=f\), whereas reverse training uses \(h=f^{-1}\).  For latent time index \(j\), let
\(p_j\) be its corresponding output-frame coordinate and set
\(v_j=\mathbb{I}\!\left[0\leq h(p_j)<N\right]\).  We encode the normalized displacement
from the identity timeline and the validity of the mapped coordinate with a two-dimensional
\emph{Residual Positional Encoding} (RPE):

\begin{equation}
\mathbf r_j=\operatorname{RPE}_h(p_j)
=\left[v_j\frac{h(p_j)-p_j}{N},\;1-v_j\right]^{\!\top}\in\mathbb{R}^{2}.
\label{eq:timing_encoding}
\end{equation}

The first component specifies the temporal displacement and the second marks a coordinate
outside the source clip.  A valid identity mapping yields \(\mathbf r_j=\mathbf 0\), so the
encoding represents only the requested temporal change. Let \(\mathbf c_{j,q}\in\mathbb{R}^{D}\) be the VACE condition token at latent time
\(j\) and spatial position \(q\).  A shared bias-free linear map projects the RPE into the
token dimension, and the resulting temporal embedding is broadcast over spatial positions:

\begin{equation}
\mathbf e_j=W_{\mathrm{RPE}}\mathbf r_j,
\qquad
\widetilde{\mathbf c}_{j,q}=\mathbf c_{j,q}+\mathbf e_j,
\qquad
W_{\mathrm{RPE}}\in\mathbb{R}^{D\times2}.
\label{eq:rpe_injection}
\end{equation}

We initialize \(W_{\mathrm{RPE}}=0\), preserving pretrained VACE at the start of training.
At inference time, the user supplies a captured source video, one or more Participant masks,
and a target timing interval.  No Dependent or Effect masks are required.

\begin{table*}[t]
\centering
\caption{Generative comparison on the paired and captured-video tracks.  W-MAE is in frames;
onset and duration errors are in seconds.}
\vspace{-2.5mm}
\label{tab:main_generative}
\scriptsize
\setlength{\tabcolsep}{9pt}
\renewcommand{\arraystretch}{0.8}
\resizebox{\textwidth}{!}{%
\begin{tabular}{lllcccccc}
\toprule
Track & Type & Method & W-MAE $\downarrow$ & tIoU $\uparrow$ & Onset $\downarrow$ & Duration $\downarrow$
& C-LPIPS $\downarrow$ & E-LPIPS $\downarrow$\\
\midrule
\multirow{8}{*}{Syn} & \multirow{6}{*}{Prompt} & VACE~\cite{jiang2025vace} & 12.677 & 0.436 & 0.433 & 0.358 & 0.232 & 0.293\\
& & Editto~\cite{bai2026editto} & 12.408 & 0.419 & 0.405 & 0.365 & 0.402 & 0.412\\
& & JoyAI-Video-Edit~\cite{xiao2026joyai} & 11.078 & 0.459 & 0.390 & 0.341 & 0.150 & 0.262\\
& & Kiwi-Edit~\cite{lin2026kiwiedit} & 11.421 & 0.467 & 0.396 & 0.308 & 0.136 & 0.234\\
& & Lucy-Edit~\cite{decart2025lucyedit} & 11.226 & 0.463 & 0.392 & 0.329 & \ranktwo{0.127} & 0.247\\
& & UniVideo~\cite{wei2026univideo} & 17.664 & 0.268 & 0.519 & 0.425 & 0.233 & 0.325\\
\addlinespace[1.5pt]
& Motion & MaskWarp-Flow+TTM~\cite{ttm} & \ranktwo{5.843} & \ranktwo{0.746} & \ranktwo{0.124} & \ranktwo{0.113} & 0.168 & \ranktwo{0.214}\\
\addlinespace[1.5pt]
& Ours & \method & \rankone{2.099} & \rankone{0.902} & \rankone{0.043} & \rankone{0.040} & \rankone{0.088} & \rankone{0.089}\\
\midrule
\multirow{8}{*}{Real} & \multirow{6}{*}{Prompt} & VACE~\cite{jiang2025vace} & 14.381 & 0.407 & 0.492 & 0.371 & 0.164 & --\\
& & Editto~\cite{bai2026editto} & 14.092 & 0.392 & 0.471 & 0.382 & 0.286 & --\\
& & JoyAI-Video-Edit~\cite{xiao2026joyai} & 13.126 & 0.438 & 0.446 & 0.348 & 0.108 & --\\
& & Kiwi-Edit~\cite{lin2026kiwiedit} & 12.784 & 0.451 & 0.432 & 0.326 & 0.097 & --\\
& & Lucy-Edit~\cite{decart2025lucyedit} & 12.913 & 0.445 & 0.438 & 0.339 & \ranktwo{0.091} & --\\
& & UniVideo~\cite{wei2026univideo} & 18.426 & 0.247 & 0.558 & 0.447 & 0.176 & --\\
\addlinespace[1.5pt]
& Motion & MaskWarp-Flow+TTM~\cite{ttm} & \ranktwo{6.172} & \ranktwo{0.695} & \ranktwo{0.193} & \ranktwo{0.166} & 0.152 & --\\
\addlinespace[1.5pt]
& Ours & \method & \rankone{2.372} & \rankone{0.841} & \rankone{0.101} & \rankone{0.071} & \rankone{0.081} & --\\
\bottomrule
\end{tabular}}
\renewcommand{\arraystretch}{1}
\vspace{0.5mm}

% \parbox{0.98\textwidth}{\scriptsize \emph{Note.} Real-track Event metrics are undefined
% because the captured inputs have no paired counterfactual target; therefore E-LPIPS is
% reported as \texttt{--}.}
\end{table*}

\begin{table*}[t]
\centering
\caption{Compositional comparison.  BG denotes the privileged OracleBG clean background.}
\vspace{-2.5mm}
\label{tab:main_compositional}
\scriptsize
\setlength{\tabcolsep}{10pt}
\renewcommand{\arraystretch}{0.8}
\resizebox{\textwidth}{!}{%
\begin{tabular}{lcccccccc}
\toprule
& \multicolumn{4}{c}{\textsc{EventRetime-Syn}} & \multicolumn{4}{c}{\textsc{EventRetime-Real}}\\
\cmidrule(lr){2-5}\cmidrule(lr){6-9}
Method & W-MAE $\downarrow$ & tIoU $\uparrow$ & C-LPIPS $\downarrow$ & E-LPIPS $\downarrow$
& W-MAE $\downarrow$ & tIoU $\uparrow$ & C-LPIPS $\downarrow$ & C-Flicker $\downarrow$\\
\midrule
MaskWarp-NN & 2.941 & 0.807 & 0.117 & 0.106 & 4.064 & 0.749 & 0.101 & 2.007\\
MaskWarp-Flow & 2.790 & \rankone{0.912} & 0.119 & 0.103 & 3.981 & 0.751 & 0.101 & 1.940\\
MaskWarp-NN+BG & 2.179 & 0.872 & \ranktwo{0.098} & \ranktwo{0.095} & 3.312 & \ranktwo{0.828} & \ranktwo{0.083} & 1.077\\
MaskWarp-Flow+BG & \rankone{2.085} & 0.877 & 0.099 & 0.100 & \ranktwo{3.252} & \rankone{0.841} & 0.084 & \ranktwo{1.075}\\
\method & \ranktwo{2.099} & \ranktwo{0.902} & \rankone{0.088} & \rankone{0.089} & \rankone{2.372} & \rankone{0.841} & \rankone{0.081} & \rankone{1.001}\\
\bottomrule
\end{tabular}}
\renewcommand{\arraystretch}{1}
\end{table*}

\begin{table*}[t]
\centering
\caption{Matched-data ablation.  All fine-tuned variants share training pairs, backbone, and
optimization budget.}
\vspace{-2.5mm}
\label{tab:matched_ablation}
\scriptsize
\setlength{\tabcolsep}{14.0pt}
\renewcommand{\arraystretch}{0.7}
\resizebox{\textwidth}{!}{%
\begin{tabular}{lllcccc}
\toprule
Track & Method & Timing control & W-MAE $\downarrow$ & tIoU $\uparrow$ & C-LPIPS $\downarrow$ & E-LPIPS $\downarrow$\\
\midrule
Syn & VACE (zero-shot) & mask + text & 12.677 & 0.436 & 0.232 & 0.293\\
& VACE-FT-Mask & mask only & 8.940 & 0.341 & 0.101 & 0.178\\
& VACE-FT-Text & mask + text & 7.410 & 0.618 & 0.094 & 0.142\\
& \method & mask + RPE & \rankone{2.099} & \rankone{0.902} & \rankone{0.088} & \rankone{0.089}\\
\midrule
Real & VACE (zero-shot) & mask + text & 14.381 & 0.407 & 0.164 & --\\
& VACE-FT-Mask & mask only & 9.860 & 0.352 & 0.104 & --\\
& VACE-FT-Text & mask + text & 8.130 & 0.574 & 0.096 & --\\
& \method & mask + RPE & \rankone{2.372} & \rankone{0.841} & \rankone{0.081} & --\\
\bottomrule
\end{tabular}}
\renewcommand{\arraystretch}{1}
\end{table*}

\section{Experiments}
\label{sec:experiments}

\subsection{Benchmarks and Metrics}
\label{sec:datasets_metrics}

\paragraph{EventRetime-Syn.}
We introduce \textsc{EventRetime-Syn}, a paired set of 80 human-validated event-retiming
examples produced by our data engine.  Each example contains a synthesized retimed input and
a temporally corresponding reference, enabling measurement of timing accuracy and regional
fidelity.  All clips contain 81 frames at 30 FPS and $832\times480$ resolution.

\paragraph{EventRetime-Real.}
We also introduce \textsc{EventRetime-Real}: 160 requests over 80 captured
clips selected from the public video collection released with Open-Sora
Plan~\cite{lin2024opensoraplan}, with two target intervals per event.  These videos are
disjoint from the OpenVidHD source clips used to construct the training set, so the track
tests robustness to a source-domain shift.  It covers appearance, disappearance, motion,
object-state, pose, and relation changes under the same clip protocol.  Because the
requested timing was not captured, this track measures request following and Context
preservation without a counterfactual target.

\paragraph{Metrics.}
On both tracks, Warp MAE compares the requested output-to-input correspondence with that
realized by the output; temporal IoU (tIoU), onset error, and duration error measure event
interval agreement.  Warp MAE is reported in frames, onset and duration errors in seconds,
and tIoU is unitless.  Context preservation uses LPIPS~\cite{zhang2018lpips}, PSNR,
SSIM~\cite{wang2004ssim}, and Context flicker.  \textsc{EventRetime-Syn} additionally permits
Event LPIPS, PSNR, and SSIM against its paired target.  Full definitions are in
Appendix~\ref{app:evaluation_metrics}.  We additionally report VideoAlign~\cite{liu2025videoalign},
HPSv3~\cite{ma2025hpsv3}, DOVER~\cite{wu2023dover}, CLIP consistency~\cite{radford2021clip},
and LAION aesthetics as no-reference quality metrics.
\subsection{Main Results}
\label{sec:main_results}

\paragraph{Generative baselines.}
We compare with VACE~\cite{jiang2025vace}, Editto~\cite{bai2026editto},
JoyAI-Video-Edit~\cite{xiao2026joyai}, Kiwi-Edit~\cite{lin2026kiwiedit},
Lucy-Edit~\cite{decart2025lucyedit}, and UniVideo~\cite{wei2026univideo}.  Each receives the
same input and a natural-language request specifying the event, Participant, source and
target intervals, rate and onset changes, and a preservation constraint; the exact protocol
is in Appendix~\ref{app:prompt_protocol}.  As a motion-control representative, we also
adapt the training-free TTM~\cite{ttm}: it receives the source first frame and the retimed
MaskWarp-Flow layer as a crude animation.  \method instead receives the continuous
correspondence.
On \textsc{EventRetime-Syn}, prompt-based Warp MAE remains between 11.078 and 17.664 frames;
TTM improves it to 5.843, while \method reaches 2.099 frames, 0.902 tIoU, and the lowest
Context and Event LPIPS (\Cref{tab:main_generative}).  On \textsc{EventRetime-Real}, TTM
reaches 6.172-frame Warp MAE and \method further reduces it to 2.372 while ranking first on
all eight timing and Context metrics (full results in
Table~\ref{tab:real_generative_full}).  Thus the advantage persists across both
prompt- and motion-control baselines on captured inputs.

\paragraph{Direct composition and imperfect masks.}
MaskWarp analytically retimes an Event layer by nearest-neighbor or optical-flow resampling
and composites it over either the input or a privileged clean background.  With precise
masks, direct composition closely follows the analytic clock, but it can retain stale Event
content, expose holes, and create seams.  \method nearly matches its timing while providing
the best Context and Event LPIPS on the paired track; on captured inputs, it attains the best
Warp MAE, Context LPIPS, and flicker (\Cref{tab:main_compositional}).

\begin{table}[h]
\centering
\captionsetup{justification=raggedright,singlelinecheck=false}
\caption{Mean performance over four imperfect-mask types on \textsc{EventRetime-Syn}; full
per-condition results are in Appendix~\ref{app:mask_robustness}.}
\vspace{-2.5mm}
\label{tab:local_mask}
\scriptsize
\setlength{\tabcolsep}{2.8pt}
\resizebox{0.96\columnwidth}{!}{%
\begin{tabular}{@{}lcccc}
\toprule
Method & W-MAE $\downarrow$ & tIoU $\uparrow$ & C-LPIPS $\downarrow$ & E-LPIPS $\downarrow$\\
\midrule
MaskWarp-NN+BG & 4.111 & \ranktwo{0.781} & \ranktwo{0.212} & \ranktwo{0.236}\\
MaskWarp-Flow+BG & \ranktwo{4.012} & 0.763 & 0.213 & 0.239\\
\method & \rankone{2.825} & \rankone{0.858} & \rankone{0.100} & \rankone{0.186}\\
\bottomrule
\end{tabular}}
\end{table}

As shown in \Cref{tab:local_mask}, we perturb only the received mask by erosion, dilation,
bounding boxes, or ellipses, whose
mean IoUs with the precise mask are 0.593, 0.738, 0.570, and 0.567.  Averaged across these
conditions, \method reduces Warp MAE from 4.012 to 2.825 and Context LPIPS from 0.212 to
0.100 relative to the strongest compositional result for each metric.  The advantage is
largest under erosion, where hard composition cannot move omitted Event pixels.

\begin{figure*}[t]
\centering
\includegraphics[width=0.95\textwidth]{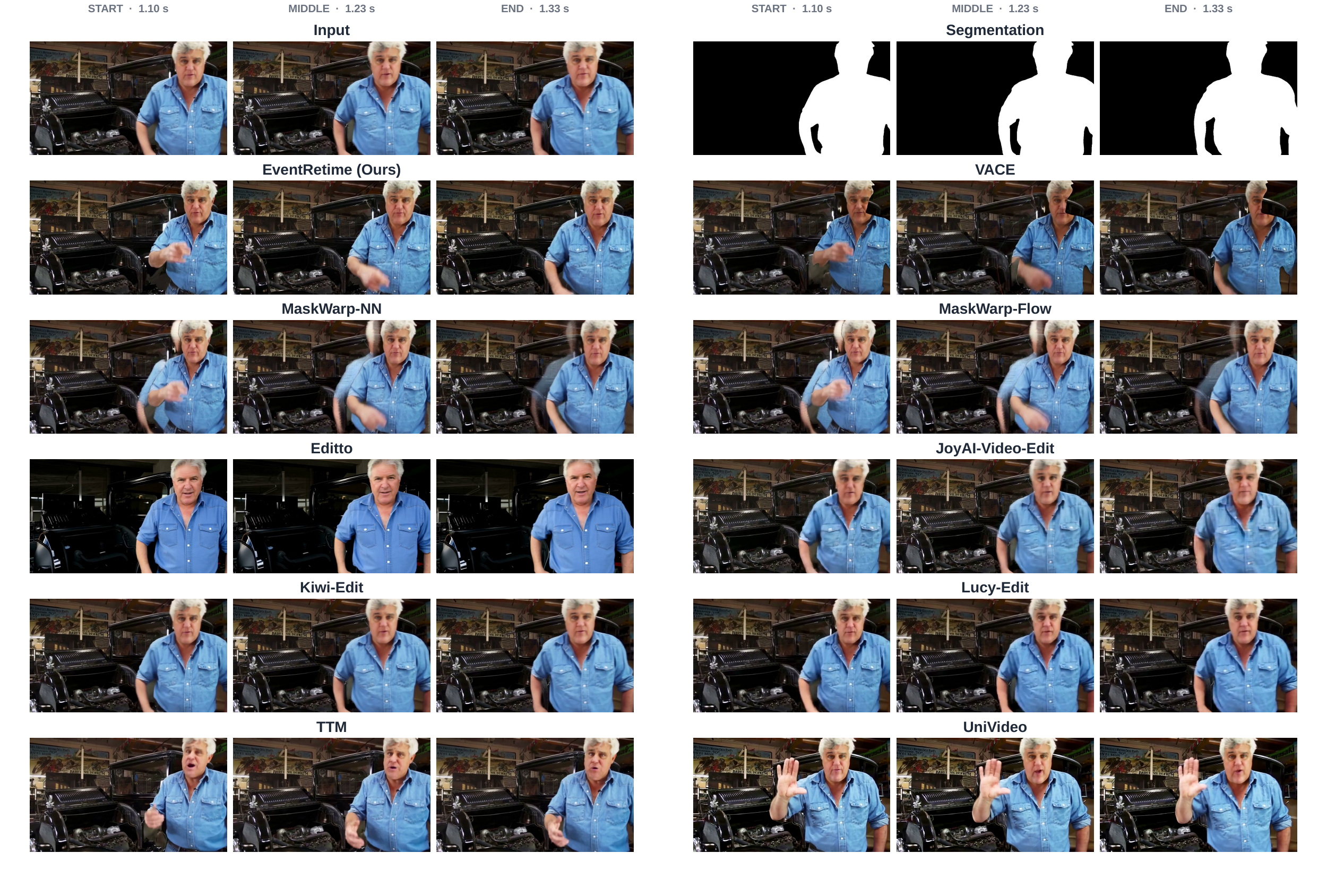}
\vspace{-8mm}
\caption{Qualitative event-retiming comparison.  The first row shows the source Input and
Participant Segmentation.  The remaining rows show three frames from each output at the
start, middle, and end of the requested interval.  The request moves the man's observed
right-hand gesture into this interval while preserving the rest of the shot.}
\label{fig:qualitative_retiming}
\vspace{-2mm}
\end{figure*}

\paragraph{Qualitative comparison.}
\Cref{fig:qualitative_retiming} exposes distinct failure modes behind the aggregate results.
The MaskWarp-NN and MaskWarp-Flow compositional baselines leave stale Participant content in the
source frames, producing severe double-image ghosts.  Editto changes the scene, while VACE
also alters the Participant placement and background instead of preserving the source
Context.  JoyAI-Video-Edit, Kiwi-Edit, and Lucy-Edit remain close to the input states across
the requested interval and therefore do not successfully realize the retiming.  UniVideo
and TTM change the Participant's action, but neither follows the motion in the observed
source event; instead, they hallucinate new gestures.  In contrast, \method moves the
original right-hand gesture through the requested interval while preserving the identity
and surrounding scene.

\begin{table*}[h]
\centering
\caption{No-reference video quality of generative methods on \textsc{EventRetime-Syn}.
The appendix reports mean $\pm$ sample standard deviation and the remaining comparisons
(Table~\ref{tab:vqa_generative_dispersion} and Appendix~\ref{app:expanded_results}).}
\vspace{-2.5mm}
\label{tab:main_vqa}
\scriptsize
\setlength{\tabcolsep}{3.2pt}
\renewcommand{\arraystretch}{0.8}
\resizebox{\textwidth}{!}{%
\begin{tabular}{llcccccccc}
\toprule
Type & Method & VA-VQ $\uparrow$ & VA-MQ $\uparrow$ & HPSv3 $\uparrow$ & DOVER-Tech. $\uparrow$
& DOVER-Aesth. $\uparrow$ & DOVER-Fused $\uparrow$ & CLIP-Cons. $\uparrow$
& LAION-Aesth. $\uparrow$\\
\midrule
\multirow{6}{*}{Prompt} & VACE~\cite{jiang2025vace} & -0.489 & -0.277 & 7.679 & -0.025 & 0.116 & 0.706 & 0.981 & 4.989\\
& Editto~\cite{bai2026editto} & \ranktwo{-0.164} & \ranktwo{-0.007} & \rankone{8.913} & \ranktwo{-0.018} & 0.108 & \rankone{0.776} & \ranktwo{0.983} & \ranktwo{5.246}\\
& JoyAI-Video-Edit~\cite{xiao2026joyai} & -0.378 & -0.161 & 7.744 & -0.021 & \rankone{0.142} & 0.766 & 0.975 & 5.160\\
& Kiwi-Edit~\cite{lin2026kiwiedit} & -0.464 & -0.308 & 7.408 & -0.024 & 0.115 & 0.706 & 0.982 & 5.008\\
& Lucy-Edit~\cite{decart2025lucyedit} & -0.593 & -0.442 & 7.493 & -0.037 & 0.093 & 0.638 & 0.981 & 4.870\\
& UniVideo~\cite{wei2026univideo} & -0.498 & -0.298 & 8.192 & -0.025 & 0.117 & 0.709 & \rankone{0.984} & 5.007\\
\addlinespace[1.5pt]
Motion & MaskWarp-Flow+TTM~\cite{ttm} & -0.314 & -0.146 & 7.724 & -0.028 & 0.109 & 0.718 & 0.979 & 5.026\\
\addlinespace[1.5pt]
Ours & \method & \rankone{-0.014} & \rankone{0.071} & \ranktwo{8.256} & \rankone{-0.015}
& \ranktwo{0.118} & \ranktwo{0.772} & \rankone{0.984} & \rankone{5.316}\\
\bottomrule
\end{tabular}}
\renewcommand{\arraystretch}{1}
\end{table*}

\paragraph{Complementary perceptual quality.}
\Cref{tab:main_vqa} shows that \method ranks first or joint first on VA-VQ, VA-MQ,
DOVER-Technical, CLIP consistency, and LAION aesthetics, and second on HPSv3,
DOVER-Aesthetic, and DOVER-Fused.  Editto scores higher on HPSv3 and DOVER-Fused, but its
Warp MAE is 12.408 frames and its tIoU is 0.419.  Thus, accurate retiming does not come at
the expense of generic video quality.  TTM improves timing over every prompt-based editor
without uniformly improving VQA, further showing why generic quality and request following
must be reported separately.  The appendix provides dispersion and the compositional and
real-track VQA comparisons.  Runtime and peak memory are reported in
Table~\ref{tab:inference_efficiency_full}.

\subsection{Ablations and Human Evaluation}
\label{sec:matched_ablation}

\paragraph{Matched data and correspondence encoding.}
The zero-shot $\rightarrow$ text-finetuned $\rightarrow$ RPE-conditioned sequence reduces
Syn Warp MAE by 10.578 frames.  In-domain text fine-tuning contributes 5.267 frames (49.8\%)
and replacing text with RPE contributes 5.311 frames (50.2\%); the Real track has the same
ordering (\Cref{tab:matched_ablation}).  Ablating the RPE components further shows that
one-dimensional displacement reduces Warp MAE from 7.410 to 2.310, while adding the validity
bit reaches 2.099 and reduces Event LPIPS from 0.106 to 0.089.  The full component table is
reported in Table~\ref{tab:full_ablations}.  A direction-specific ablation further
shows why both counterfactual directions are required to cover the input and output domains
of the two evaluation tracks.

\paragraph{Participant-to-Dependent propagation.}
We cross the training probability $q_D$ of dropping a Dependent mask with complete
Participant--Dependent support $P\cup D$ and Participant-only input $P$.  Temporal overlap
is measured separately over Participant and Dependent regions, with Dependent LPIPS measuring
appearance fidelity.

\begin{table}[h]
\centering
\captionsetup{justification=raggedright,singlelinecheck=false}
\caption{Participant-to-Dependent propagation with and without Dependent-mask dropout.}
\vspace{-2.5mm}
\label{tab:dependent_propagation}
\scriptsize
\setlength{\tabcolsep}{3.1pt}
\resizebox{0.96\linewidth}{!}{%
\begin{tabular}{lcccc}
\toprule
Train Dep.-dropout & Test mask & P-tIoU $\uparrow$ & D-tIoU $\uparrow$ & D-LPIPS $\downarrow$\\
\midrule
$q_D=0.0$ & $P\cup D$ & 0.90 & 0.87 & 0.108\\
$q_D=0.0$ & $P$ only & 0.86 & 0.53 & 0.224\\
\midrule
$q_D=0.8$ & $P\cup D$ & 0.90 & 0.88 & 0.101\\
$q_D=0.8$ & $P$ only & 0.88 & 0.79 & 0.137\\
\bottomrule
\end{tabular}}
\end{table}

As shown in \Cref{tab:dependent_propagation}, without Dependent dropout, removing $D$ at test time lowers D-tIoU from 0.87 to 0.53 and
raises D-LPIPS from 0.108 to 0.224.  With $q_D=0.8$, Participant-only D-tIoU rises by 0.26
and D-LPIPS falls by 38.8\%, without reducing complete-support performance.  This directly
supports learned propagation from a selected Participant to unmarked coupled content.

\paragraph{Human evaluation.}
Eleven trained annotators evaluated all 160 real-track requests.  Three distinct annotators
per comparison independently judged timing following, locality, and overall quality, with
ties allowed, yielding 480 judgments per comparison and criterion.

\begin{figure}[h]
\centering
\resizebox{0.88\linewidth}{!}{% Human-evaluation vote distributions. Each bar has total width 10, so one
% TikZ unit represents 10% of the 480 judgments for a comparison/criterion.
\definecolor{humanours}{RGB}{244,143,177}
\definecolor{humantie}{RGB}{215,215,215}
\definecolor{humanbaseline}{RGB}{76,120,168}

\begin{tikzpicture}[
  x=0.061\linewidth,
  y=0.88cm,
]
\newcommand{\votebar}[5]{%
  \node[anchor=east,font=\footnotesize] at (-0.18,{#1+0.13}) {#4};
  \fill[humanours] (0,#1) rectangle (#2,{#1+0.26});
  \fill[humantie] (#2,#1) rectangle (#3,{#1+0.26});
  \fill[humanbaseline] (#3,#1) rectangle (10,{#1+0.26});
  \draw[black!45,line width=0.25pt] (0,#1) rectangle (10,{#1+0.26});
  \node[font=\scriptsize\bfseries] at ({0.5*(#2)},{#1+0.13}) {#5\%};
}
\newcommand{\panelaxis}[1]{%
  \draw[black!45,line width=0.3pt] (0,#1) -- (10,#1);
  \foreach \x/\lab in {0/0,5/50,10/100}{
    \draw[black!45,line width=0.3pt] (\x,#1) -- (\x,#1-0.07);
    \node[anchor=north,font=\scriptsize] at (\x,#1-0.08) {\lab};
  }
}

% Compact shared legend. The full method name is defined in the caption.
\fill[humanours] (0.0,0.78) rectangle (0.34,0.99);
\node[anchor=west,font=\scriptsize] at (0.46,0.885) {Ours};
\fill[humantie] (2.55,0.78) rectangle (2.89,0.99);
\node[anchor=west,font=\scriptsize] at (3.01,0.885) {Tie};
\fill[humanbaseline] (4.50,0.78) rectangle (4.84,0.99);
\node[anchor=west,font=\scriptsize] at (4.96,0.885) {Baseline};

% Timing following.
\node[anchor=west,font=\footnotesize\bfseries] at (-3.85,0.34) {Timing following};
\votebar{-0.12}{3.0000}{4.6250}{MW-Flow}{30.0}
\votebar{-0.44}{2.6250}{4.1875}{MW-Flow+BG}{26.3}
% The reported TTM shares sum to 99.9% after rounding; normalize only the bar widths.
\votebar{-0.76}{7.8178}{8.8989}{MW-Flow+TTM}{78.1}
\votebar{-1.08}{9.3750}{9.8750}{Kiwi-Edit}{93.8}
\votebar{-1.40}{9.5000}{9.9375}{Lucy-Edit}{95.0}

% Retiming locality.
\node[anchor=west,font=\footnotesize\bfseries] at (-3.85,-1.79) {Retiming locality};
\votebar{-2.22}{9.2500}{9.8750}{MW-Flow}{92.5}
\votebar{-2.54}{4.5000}{7.2500}{MW-Flow+BG}{45.0}
\votebar{-2.86}{9.6000}{9.6000}{MW-Flow+TTM}{96.0}
\votebar{-3.18}{6.1250}{8.1250}{Kiwi-Edit}{61.3}
\votebar{-3.50}{5.5000}{8.0000}{Lucy-Edit}{55.0}

% Quality preference.
\node[anchor=west,font=\footnotesize\bfseries] at (-3.85,-3.89) {Quality preference};
\votebar{-4.32}{8.8750}{9.6250}{MW-Flow}{88.8}
\votebar{-4.64}{7.7500}{8.7500}{MW-Flow+BG}{77.5}
% The reported TTM shares sum to 99.9% after rounding; normalize only the bar widths.
\votebar{-4.96}{6.1261}{9.2292}{MW-Flow+TTM}{61.2}
\votebar{-5.28}{5.3750}{8.0000}{Kiwi-Edit}{53.8}
\votebar{-5.60}{5.8125}{8.3125}{Lucy-Edit}{58.1}
\panelaxis{-5.92}
\node[anchor=north,font=\footnotesize] at (5,-6.20) {Vote share (\%)};
\end{tikzpicture}}
\vspace{-2mm}
\caption{Human evaluation on 160 real-track requests.  Pink, gray, and blue denote preference
for \method, ties, and the baseline; labels inside pink segments show our win rate.}
\label{fig:human_evaluation}
\end{figure}
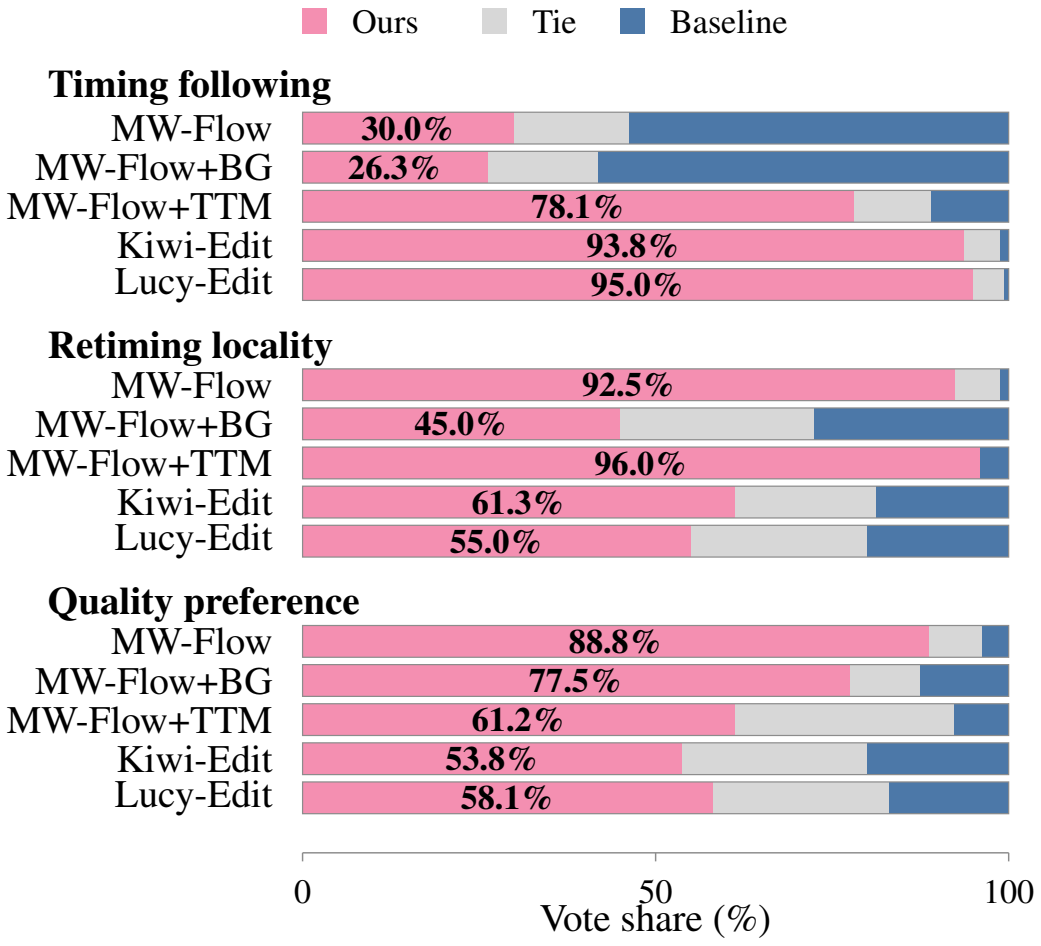

Against MaskWarp-Flow, annotators prefer \method for locality in 92.5\% and quality in
88.8\% of judgments, although direct warping makes timing more visibly explicit.  Against
Kiwi-Edit and Lucy-Edit, \method receives 450/480 and 456/480 timing wins, respectively, and
more wins than losses for both locality and quality.  Against MaskWarp-Flow+TTM, the reported
ours/tie/baseline shares are 78.1/10.8/11.0\% for timing following, 96.0/0.0/4.0\% for
retiming locality, and 61.2/31.0/7.7\% for quality preference.  The human results therefore complement
correspondence-based metrics: direct composition can expose the analytic timing clearly,
whereas generative reconstruction better confines the edit and improves perceptual quality.

\section{Conclusion}
\label{sec:conclusion}

We introduce generative event retiming and the \textsc{EventRetime-Syn} and
\textsc{EventRetime-Real} evaluation tracks.  Using explicit temporal correspondence,
\method moves selected events while preserving Context, follows timing more reliably than
six prompt-based editing models and the motion-control TTM baseline, and is more robust than
hard composition under inaccurate masks.

\section*{Acknowledgments}
This work was conducted during Xiangbo Gao's internship at Adobe Research.
% \FloatBarrier

{\small
% Keep the combined bibliography on two pages.
\fontsize{9}{10.5}\selectfont
\setlength{\bibsep}{0pt}
\bibliographystyle{ieeenat_fullname}
\bibliography{main}
}
\clearpage
\maketitlesupplementary
\appendix

% Supplementary floats and equations use a separate, unambiguous A-series.
\setcounter{table}{0}
\setcounter{figure}{0}
\setcounter{equation}{0}
\renewcommand{\thetable}{A\arabic{table}}
\renewcommand{\thefigure}{A\arabic{figure}}
\renewcommand{\theequation}{A\arabic{equation}}
\renewcommand{\theHtable}{supp.table.\arabic{table}}
\renewcommand{\theHfigure}{supp.figure.\arabic{figure}}
\renewcommand{\theHequation}{supp.equation.\arabic{equation}}

\begin{table*}[h]
\centering
\caption{No-reference quality of compositional methods on \textsc{EventRetime-Syn}.}
\vspace{-3mm}
\label{tab:vqa_compositional}
\scriptsize
\setlength{\tabcolsep}{3.2pt}
\resizebox{\textwidth}{!}{%
\begin{tabular}{lcccccccc}
\toprule
Method & VA-VQ $\uparrow$ & VA-MQ $\uparrow$ & HPSv3 $\uparrow$ & DOVER-Tech. $\uparrow$ & DOVER-Aesth. $\uparrow$ & DOVER-Fused $\uparrow$ & CLIP-Cons. $\uparrow$ & LAION-Aesth. $\uparrow$\\
\midrule
MaskWarp-NN & -0.334 & -0.160 & 7.071 & -0.049 & \ranktwo{0.107} & 0.633 & \ranktwo{0.982} & 4.989\\
MaskWarp-Flow & \ranktwo{-0.241} & \ranktwo{-0.135} & 7.055 & -0.051 & 0.101 & 0.641 & \ranktwo{0.982} & 5.005\\
MaskWarp-NN+OracleBG & -0.477 & -0.229 & \ranktwo{7.703} & \ranktwo{-0.033} & 0.106 & \ranktwo{0.673} & \rankone{0.984} & \ranktwo{5.027}\\
MaskWarp-Flow+OracleBG & -0.530 & -0.238 & 7.603 & -0.036 & 0.102 & 0.660 & \rankone{0.984} & 5.005\\
\midrule
\method & \rankone{-0.014} & \rankone{0.071} & \rankone{8.256} & \rankone{-0.015} & \rankone{0.118} & \rankone{0.772} & \rankone{0.984} & \rankone{5.316}\\
\bottomrule
\end{tabular}}
\end{table*}

\section{Expanded Quantitative Results}
\label{app:expanded_results}

This appendix preserves the full metric matrices summarized by the compact tables in the
main paper.  It also records baseline construction details and the complementary
no-reference comparisons.

\subsection{Compositional Baseline Details}
\label{app:expanded_baselines}

Given an Event segmentation~\cite{ravi2024sam2}, MaskWarp isolates the corresponding pixels,
retimes the extracted layer using Equation~(\ref{eq:warp}), and composites it back into the video.
MaskWarp-NN uses nearest-neighbor temporal sampling and pastes the retimed layer over the
original frames~\cite{lu2013timeline}; it preserves observed pixels but can repeat or skip
frames.  MaskWarp-Flow uses RAFT optical-flow interpolation~\cite{teed2020raft,lu2020layered}
to reduce discretization artifacts.  The OracleBG variants instead composite onto a clean
background produced by ROSE~\cite{miao2025rose}, isolating errors caused by stale Event
content. 

\subsection{No-Reference Quality on EventRetime-Syn}

For generative methods, \Cref{tab:vqa_generative_dispersion} reports means together with
per-example variation.  \method ranks first or joint first on VideoAlign visual and motion
quality, DOVER-Technical, CLIP consistency, and LAION aesthetics, and second on the other
three metrics.  Editto attains higher HPSv3 and DOVER-Fused values but has 12.408-frame Warp
MAE and 0.419 tIoU.  TTM improves request following over the prompt-based editors, while its
VQA scores remain within their broad range.  Generic quality can therefore be high even when
the requested temporal edit is not executed, and vice versa.

Against compositional outputs, \Cref{tab:vqa_compositional} shows a complementary result.
Direct resampling may preserve frame features while creating repeated frames, flow ghosts,
or layer seams.  \method ranks first or joint first on all eight metrics, despite using no
privileged clean background.

\subsection{Full EventRetime-Real Results}

\begin{table*}[t]
\centering
\caption{Full compositional comparison on 160 \textsc{EventRetime-Real} requests.}
\vspace{-3mm}
\label{tab:real_compositional_full}
\scriptsize
\setlength{\tabcolsep}{3.2pt}
\begin{tabular}{lcccccccc}
\toprule
& \multicolumn{4}{c}{Retiming} & \multicolumn{4}{c}{Context}\\
\cmidrule(lr){2-5}\cmidrule(lr){6-9}
Method & W-MAE $\downarrow$ & tIoU $\uparrow$ & On. $\downarrow$ & Dur. $\downarrow$
& LPIPS $\downarrow$ & PSNR $\uparrow$ & SSIM $\uparrow$ & Flk. $\downarrow$\\
\midrule
MaskWarp-NN & 4.064 & 0.749 & \ranktwo{0.102} & 0.111 & 0.101 & 23.729 & 0.823 & 2.007\\
MaskWarp-Flow & 3.981 & 0.751 & 0.112 & \ranktwo{0.103} & 0.101 & 23.787 & 0.824 & 1.940\\
MaskWarp-NN+OracleBG & 3.312 & \ranktwo{0.828} & 0.108 & 0.122 & \ranktwo{0.083} & \ranktwo{26.258} & \rankone{0.908} & 1.077\\
MaskWarp-Flow+OracleBG & \ranktwo{3.252} & \rankone{0.841} & 0.107 & 0.120 & 0.084 & \ranktwo{26.258} & \rankone{0.908} & \ranktwo{1.075}\\
\midrule
\method & \rankone{2.372} & \rankone{0.841} & \rankone{0.101} & \rankone{0.071} & \rankone{0.081} & \rankone{29.105} & \ranktwo{0.902} & \rankone{1.001}\\
\bottomrule
\end{tabular}
\end{table*}

\begin{table*}[t]
\centering
\caption{No-reference quality of compositional methods on \textsc{EventRetime-Real}.}
\vspace{-3mm}
\label{tab:vqa_real_compositional}
\scriptsize
\setlength{\tabcolsep}{3.2pt}
\resizebox{\textwidth}{!}{%
\begin{tabular}{lcccccccc}
\toprule
Method & VA-VQ $\uparrow$ & VA-MQ $\uparrow$ & HPSv3 $\uparrow$ & DOVER-Tech. $\uparrow$ & DOVER-Aesth. $\uparrow$ & DOVER-Fused $\uparrow$ & CLIP-Cons. $\uparrow$ & LAION-Aesth. $\uparrow$\\
\midrule
MaskWarp-NN & -0.292 & -0.128 & 7.218 & -0.044 & \ranktwo{0.115} & 0.652 & 0.983 & 5.047\\
MaskWarp-Flow & \ranktwo{-0.207} & \ranktwo{-0.102} & 7.196 & -0.046 & 0.109 & 0.660 & 0.983 & 5.061\\
MaskWarp-NN+OracleBG & -0.421 & -0.191 & \ranktwo{7.846} & \ranktwo{-0.029} & 0.113 & \ranktwo{0.691} & 0.984 & \ranktwo{5.086}\\
MaskWarp-Flow+OracleBG & -0.468 & -0.203 & 7.754 & -0.032 & 0.108 & 0.678 & \rankone{0.986} & 5.066\\
\midrule
\method & \rankone{-0.041} & \rankone{0.052} & \rankone{8.372} & \rankone{-0.015} & \rankone{0.124} & \rankone{0.789} & \ranktwo{0.985} & \rankone{5.357}\\
\bottomrule
\end{tabular}}
\end{table*}

\Cref{tab:real_compositional_full} expands the summary in Table~\ref{tab:main_compositional}.
Without a privileged background, \method ranks first or joint first on seven of eight timing
and Context metrics and second on SSIM.  It also leads seven of eight no-reference metrics in
\Cref{tab:vqa_real_compositional}; the OracleBG flow variant exceeds it only by 0.001 on CLIP
consistency.

\begin{table*}[t]
\centering
\caption{Full generative comparison on \textsc{EventRetime-Real}.}
\vspace{-3mm}
\label{tab:real_generative_full}
\scriptsize
\setlength{\tabcolsep}{2.4pt}
\resizebox{\textwidth}{!}{%
\begin{tabular}{llcccccccc}
\toprule
& & \multicolumn{4}{c}{Retiming} & \multicolumn{4}{c}{Context}\\
\cmidrule(lr){3-6}\cmidrule(lr){7-10}
Type & Method & W-MAE $\downarrow$ & tIoU $\uparrow$ & On. $\downarrow$ & Dur. $\downarrow$
& LPIPS $\downarrow$ & PSNR $\uparrow$ & SSIM $\uparrow$ & Flk. $\downarrow$\\
\midrule
\multirow{6}{*}{Prompt} & VACE~\cite{jiang2025vace} & 14.381 & 0.407 & 0.492 & 0.371 & 0.164 & 20.842 & 0.724 & 1.612\\
& Editto~\cite{bai2026editto} & 14.092 & 0.392 & 0.471 & 0.382 & 0.286 & 16.317 & 0.574 & 2.046\\
& JoyAI-Video-Edit~\cite{xiao2026joyai} & 13.126 & 0.438 & 0.446 & 0.348 & 0.108 & 26.284 & 0.879 & 1.487\\
& Kiwi-Edit~\cite{lin2026kiwiedit} & 12.784 & 0.451 & 0.432 & 0.326 & 0.097 & 25.736 & 0.871 & 1.204\\
& Lucy-Edit~\cite{decart2025lucyedit} & 12.913 & 0.445 & 0.438 & 0.339 & \ranktwo{0.091} & \ranktwo{26.481} & \ranktwo{0.891} & \ranktwo{1.137}\\
& UniVideo~\cite{wei2026univideo} & 18.426 & 0.247 & 0.558 & 0.447 & 0.176 & 19.736 & 0.681 & 1.934\\
\addlinespace[1.5pt]
Motion & MaskWarp-Flow+TTM~\cite{ttm} & \ranktwo{6.172} & \ranktwo{0.695} & \ranktwo{0.193} & \ranktwo{0.166} & 0.152 & 22.638 & 0.784 & 1.665\\
\addlinespace[1.5pt]
Ours & \method & \rankone{2.372} & \rankone{0.841} & \rankone{0.101} & \rankone{0.071} & \rankone{0.081} & \rankone{29.105} & \rankone{0.902} & \rankone{1.001}\\
\bottomrule
\end{tabular}}
\end{table*}

\begin{table*}[t]
\centering
\caption{No-reference quality of generative methods on \textsc{EventRetime-Real}.}
\vspace{-3mm}
\label{tab:vqa_real_generative}
\scriptsize
\setlength{\tabcolsep}{3.2pt}
\resizebox{\textwidth}{!}{%
\begin{tabular}{llcccccccc}
\toprule
Type & Method & VA-VQ $\uparrow$ & VA-MQ $\uparrow$ & HPSv3 $\uparrow$ & DOVER-Tech. $\uparrow$ & DOVER-Aesth. $\uparrow$ & DOVER-Fused $\uparrow$ & CLIP-Cons. $\uparrow$ & LAION-Aesth. $\uparrow$\\
\midrule
\multirow{6}{*}{Prompt} & VACE~\cite{jiang2025vace} & -0.432 & -0.221 & 7.842 & -0.022 & 0.122 & 0.719 & 0.982 & 5.052\\
& Editto~\cite{bai2026editto} & \ranktwo{-0.118} & \ranktwo{0.026} & \rankone{9.031} & \rankone{-0.013} & 0.114 & \ranktwo{0.784} & 0.984 & 5.302\\
& JoyAI-Video-Edit~\cite{xiao2026joyai} & -0.324 & -0.109 & 7.912 & -0.019 & \rankone{0.148} & 0.778 & 0.977 & \ranktwo{5.315}\\
& Kiwi-Edit~\cite{lin2026kiwiedit} & -0.405 & -0.251 & 7.581 & -0.022 & 0.121 & 0.719 & 0.983 & 5.064\\
& Lucy-Edit~\cite{decart2025lucyedit} & -0.536 & -0.387 & 7.642 & -0.034 & 0.099 & 0.654 & 0.982 & 4.931\\
& UniVideo~\cite{wei2026univideo} & -0.441 & -0.242 & 8.341 & -0.023 & 0.123 & 0.724 & \rankone{0.986} & 5.074\\
\addlinespace[1.5pt]
Motion & MaskWarp-Flow+TTM~\cite{ttm} & -0.293 & -0.127 & 7.817 & -0.026 & 0.114 & 0.724 & 0.981 & 5.064\\
\addlinespace[1.5pt]
Ours & \method & \rankone{-0.041} & \rankone{0.052} & \ranktwo{8.372} & \ranktwo{-0.015} & \ranktwo{0.124} & \rankone{0.789} & \ranktwo{0.985} & \rankone{5.357}\\
\bottomrule
\end{tabular}}
\end{table*}

The full real-track generative results in \Cref{tab:real_generative_full} show that \method
ranks first on all eight task-specific metrics.  Relative to TTM, the strongest competing
baseline, it reduces Warp MAE by 61.6\%, onset error by 47.7\%, and duration error by
57.2\%.  Relative to Lucy-Edit, the strongest Context baseline, it reduces Context LPIPS by
11.0\% and flicker by 12.0\%.  In \Cref{tab:vqa_real_generative}, \method is the only model
ranked in the top two on every no-reference metric, reinforcing that perceptual quality and
retiming correctness are complementary axes.

\section{Additional Implementation and Reporting Details}
\label{app:implementation}

\subsection{Per-Example Dispersion for the Main Results}
\label{app:result_dispersion}

\Cref{tab:prompt_retiming_dispersion,tab:vqa_generative_dispersion,%
tab:compositing_clean_dispersion,tab:local_mask_dispersion} expand the compact main-paper
results with full metric matrices and per-example dispersion.
Each entry reports the mean and the per-example sample standard deviation.  For a method
and metric with observations $x_1,\ldots,x_{80}$, we compute
$s=\sqrt{\sum_{i=1}^{80}(x_i-\bar{x})^2/79}$ over the paired evaluation examples, separately
for every method and metric.  Thus, no distributions are pooled or transferred across
methods.  For the imperfect-mask summary, we first average the four mask conditions within
each pair and then compute the sample standard deviation across the resulting 80 pair-level
averages, preserving the dependence among mask conditions from the same pair.  These
standard deviations quantify variation among evaluation examples; they are not standard
errors or confidence intervals for the mean.

\begin{table*}[t]
\centering
\caption{Per-example dispersion for the paired generative comparison summarized in
Table~\ref{tab:main_generative}.  Each entry reports the mean $\pm$ sample standard
deviation across the 80 evaluation outputs.}
\vspace{-3mm}
\label{tab:prompt_retiming_dispersion}
\scriptsize
\setlength{\tabcolsep}{2.2pt}
\resizebox{\textwidth}{!}{%
\begin{tabular}{llccccccccccc}
\toprule
& & \multicolumn{4}{c}{Retiming} & \multicolumn{4}{c}{Context} & \multicolumn{3}{c}{Event}\\
\cmidrule(lr){3-6}\cmidrule(lr){7-10}\cmidrule(lr){11-13}
Type & Method & W-MAE $\downarrow$ & tIoU $\uparrow$ & On. $\downarrow$ & Dur. $\downarrow$
& LPIPS $\downarrow$ & PSNR $\uparrow$ & SSIM $\uparrow$ & Flk. $\downarrow$
& LPIPS $\downarrow$ & PSNR $\uparrow$ & SSIM $\uparrow$\\
\midrule
\multirow{6}{*}{Prompt} & VACE~\cite{jiang2025vace} & \meanstd{12.677}{1.093} & \meanstd{0.436}{0.046} & \meanstd{0.433}{0.031} & \meanstd{0.358}{0.015} & \meanstd{0.232}{0.056} & \meanstd{17.990}{4.051} & \meanstd{0.608}{0.134} & \meanstd{1.787}{0.157} & \meanstd{0.293}{0.093} & \meanstd{15.378}{2.786} & \meanstd{0.552}{0.101}\\
& Editto~\cite{bai2026editto} & \meanstd{12.408}{1.707} & \meanstd{0.419}{0.038} & \meanstd{0.405}{0.043} & \meanstd{0.365}{0.016} & \meanstd{0.402}{0.127} & \meanstd{14.400}{2.971} & \meanstd{0.486}{0.155} & \meanstd{2.158}{0.178} & \meanstd{0.412}{0.107} & \meanstd{12.977}{1.973} & \meanstd{0.439}{0.110}\\
& JoyAI-Video-Edit~\cite{xiao2026joyai} & \meanstd{11.078}{1.892} & \meanstd{0.459}{0.038} & \meanstd{0.390}{0.030} & \meanstd{0.341}{0.029} & \meanstd{0.150}{0.046} & \ranktwo{\meanstd{24.621}{4.127}} & \meanstd{0.861}{0.062} & \meanstd{1.761}{0.100} & \meanstd{0.262}{0.107} & \meanstd{17.072}{3.440} & \meanstd{0.749}{0.080}\\
& Kiwi-Edit~\cite{lin2026kiwiedit} & \meanstd{11.421}{1.838} & \meanstd{0.467}{0.043} & \meanstd{0.396}{0.034} & \meanstd{0.308}{0.030} & \meanstd{0.136}{0.056} & \meanstd{23.925}{5.235} & \meanstd{0.853}{0.113} & \meanstd{1.397}{0.129} & \meanstd{0.234}{0.128} & \meanstd{17.282}{3.399} & \ranktwo{\meanstd{0.754}{0.106}}\\
& Lucy-Edit~\cite{decart2025lucyedit} & \meanstd{11.226}{1.853} & \meanstd{0.463}{0.044} & \meanstd{0.392}{0.032} & \meanstd{0.329}{0.026} & \ranktwo{\meanstd{0.127}{0.087}} & \meanstd{24.222}{4.763} & \ranktwo{\meanstd{0.864}{0.079}} & \ranktwo{\meanstd{1.312}{0.115}} & \meanstd{0.247}{0.133} & \meanstd{16.799}{3.855} & \meanstd{0.752}{0.099}\\
& UniVideo~\cite{wei2026univideo} & \meanstd{17.664}{1.926} & \meanstd{0.268}{0.049} & \meanstd{0.519}{0.042} & \meanstd{0.425}{0.044} & \meanstd{0.233}{0.054} & \meanstd{17.754}{4.432} & \meanstd{0.586}{0.162} & \meanstd{2.234}{0.195} & \meanstd{0.325}{0.117} & \meanstd{14.214}{2.687} & \meanstd{0.514}{0.119}\\
\addlinespace[1.5pt]
Motion & MaskWarp-Flow+TTM~\cite{ttm} & \ranktwo{\meanstd{5.843}{1.627}} & \ranktwo{\meanstd{0.746}{0.138}} & \ranktwo{\meanstd{0.124}{0.057}} & \ranktwo{\meanstd{0.113}{0.052}} & \meanstd{0.168}{0.042} & \meanstd{21.437}{2.386} & \meanstd{0.762}{0.061} & \meanstd{1.584}{0.317} & \ranktwo{\meanstd{0.214}{0.038}} & \ranktwo{\meanstd{19.826}{2.143}} & \meanstd{0.688}{0.056}\\
\addlinespace[1.5pt]
Ours & \method & \rankone{\meanstd{2.099}{0.355}} & \rankone{\meanstd{0.902}{0.061}} & \rankone{\meanstd{0.043}{0.008}} & \rankone{\meanstd{0.040}{0.008}} & \rankone{\meanstd{0.088}{0.005}} & \rankone{\meanstd{28.892}{0.991}} & \rankone{\meanstd{0.902}{0.035}} & \rankone{\meanstd{0.891}{0.017}} & \rankone{\meanstd{0.089}{0.015}} & \rankone{\meanstd{28.382}{0.598}} & \rankone{\meanstd{0.798}{0.110}}\\
\bottomrule
\end{tabular}}
\end{table*}

\paragraph{Generative comparison.}
\Cref{tab:prompt_retiming_dispersion} shows that the prompt-based baselines have Warp-MAE
standard deviations of 1.093--1.926 frames; the motion-control TTM baseline has a standard
deviation of 1.627 frames, compared with 0.355 for \method.  The mean gap remains
pronounced: TTM is the closest baseline at 5.843-frame Warp MAE, whereas \method attains
2.099 frames.  \method also combines a mean tIoU of 0.902 with a standard deviation of
0.061, while its mean onset and duration errors are 0.043 and 0.040 seconds, respectively.
Thus, the aggregate timing advantage remains clear under per-example variation.

\begin{table*}[t]
\centering
\caption{Per-example dispersion for the paired generative no-reference comparison.  Each
entry reports the mean $\pm$ sample standard deviation
across the 80 evaluation outputs.}
\vspace{-3mm}
\label{tab:vqa_generative_dispersion}
\scriptsize
\setlength{\tabcolsep}{2.5pt}
\resizebox{\textwidth}{!}{%
\begin{tabular}{llcccccccc}
\toprule
Type & Method & VA-VQ $\uparrow$ & VA-MQ $\uparrow$ & HPSv3 $\uparrow$ &
DOVER-Tech. $\uparrow$ & DOVER-Aesth. $\uparrow$ &
DOVER-Fused $\uparrow$ & CLIP-Cons. $\uparrow$ & LAION-Aesth. $\uparrow$\\
\midrule
\multirow{6}{*}{Prompt} & VACE~\cite{jiang2025vace}
& \meanstd{-0.489}{0.083}
& \meanstd{-0.277}{0.104}
& \meanstd{7.679}{0.472}
& \meanstd{-0.025}{0.014}
& \meanstd{0.116}{0.036}
& \meanstd{0.706}{0.078}
& \meanstd{0.981}{0.010}
& \meanstd{4.989}{0.329}\\

& Editto~\cite{bai2026editto}
& \ranktwo{\meanstd{-0.164}{0.096}}
& \ranktwo{\meanstd{-0.007}{0.118}}
& \rankone{\meanstd{8.913}{0.391}}
& \ranktwo{\meanstd{-0.018}{0.016}}
& \meanstd{0.108}{0.039}
& \rankone{\meanstd{0.776}{0.071}}
& \ranktwo{\meanstd{0.983}{0.008}}
& \ranktwo{\meanstd{5.246}{0.314}}\\

& JoyAI-Video-Edit~\cite{xiao2026joyai}
& \meanstd{-0.378}{0.074}
& \meanstd{-0.161}{0.109}
& \meanstd{7.744}{0.438}
& \meanstd{-0.021}{0.012}
& \rankone{\meanstd{0.142}{0.031}}
& \meanstd{0.766}{0.064}
& \meanstd{0.975}{0.011}
& \meanstd{5.160}{0.307}\\

& Kiwi-Edit~\cite{lin2026kiwiedit}
& \meanstd{-0.464}{0.081}
& \meanstd{-0.308}{0.111}
& \meanstd{7.408}{0.501}
& \meanstd{-0.024}{0.013}
& \meanstd{0.115}{0.035}
& \meanstd{0.706}{0.079}
& \meanstd{0.982}{0.009}
& \meanstd{5.008}{0.336}\\

& Lucy-Edit~\cite{decart2025lucyedit}
& \meanstd{-0.593}{0.069}
& \meanstd{-0.442}{0.097}
& \meanstd{7.493}{0.461}
& \meanstd{-0.037}{0.018}
& \meanstd{0.093}{0.034}
& \meanstd{0.638}{0.086}
& \meanstd{0.981}{0.009}
& \meanstd{4.870}{0.331}\\

& UniVideo~\cite{wei2026univideo}
& \meanstd{-0.498}{0.077}
& \meanstd{-0.298}{0.102}
& \meanstd{8.192}{0.423}
& \meanstd{-0.025}{0.013}
& \meanstd{0.117}{0.035}
& \meanstd{0.709}{0.075}
& \rankone{\meanstd{0.984}{0.008}}
& \meanstd{5.007}{0.301}\\

\addlinespace[1.5pt]
Motion & MaskWarp-Flow+TTM~\cite{ttm}
& \meanstd{-0.314}{0.097}
& \meanstd{-0.146}{0.113}
& \meanstd{7.724}{0.448}
& \meanstd{-0.028}{0.014}
& \meanstd{0.109}{0.034}
& \meanstd{0.718}{0.072}
& \meanstd{0.979}{0.010}
& \meanstd{5.026}{0.337}\\

\addlinespace[1.5pt]
Ours & \method
& \rankone{\meanstd{-0.014}{0.089}}
& \rankone{\meanstd{0.071}{0.113}}
& \ranktwo{\meanstd{8.256}{0.407}}
& \rankone{\meanstd{-0.015}{0.015}}
& \ranktwo{\meanstd{0.118}{0.034}}
& \ranktwo{\meanstd{0.772}{0.069}}
& \rankone{\meanstd{0.984}{0.008}}
& \rankone{\meanstd{5.316}{0.318}}\\

\bottomrule
\end{tabular}}
\end{table*}

\paragraph{No-reference quality.}
The no-reference metrics in \Cref{tab:vqa_generative_dispersion} also vary considerably
across examples.  Across methods, DOVER-Technical standard deviations span 0.012--0.018,
while the means occupy the narrow range from $-0.037$ to $-0.015$.  HPSv3 standard
deviations range from 0.391 to 0.501; the VA-VQ and VA-MQ standard deviations range from
0.069 to 0.097 and from 0.097 to 0.118, respectively.  These measurements support
the main-paper conclusion that accurate retiming is compatible with competitive generic
video quality.  TTM's values fall within the same broad ranges, so its task-specific timing
gain over prompt-based editors should not be inferred from VQA alone.

\begin{table*}[t]
\centering
\caption{Per-example dispersion for the paired compositional comparison summarized in
Table~\ref{tab:main_compositional}.  Each entry reports the mean $\pm$ sample standard deviation
across the 80 evaluation outputs.}
\vspace{-3mm}
\label{tab:compositing_clean_dispersion}
\scriptsize
\setlength{\tabcolsep}{2.0pt}
\resizebox{\textwidth}{!}{%
\begin{tabular}{lccccccccccc}
\toprule
& \multicolumn{4}{c}{Retiming} & \multicolumn{4}{c}{Context} & \multicolumn{3}{c}{Event}\\
\cmidrule(lr){2-5}\cmidrule(lr){6-9}\cmidrule(lr){10-12}

Method & W-MAE $\downarrow$ & tIoU $\uparrow$ & On. $\downarrow$ & Dur. $\downarrow$
& LPIPS $\downarrow$ & PSNR $\uparrow$ & SSIM $\uparrow$ & Flk. $\downarrow$
& LPIPS $\downarrow$ & PSNR $\uparrow$ & SSIM $\uparrow$\\

\midrule

MaskWarp-NN
& \meanstd{2.941}{0.428}
& \meanstd{0.807}{0.061}
& \meanstd{0.112}{0.026}
& \meanstd{0.118}{0.028}
& \meanstd{0.117}{0.032}
& \meanstd{23.052}{1.684}
& \meanstd{0.807}{0.046}
& \meanstd{1.877}{0.382}
& \meanstd{0.106}{0.027}
& \meanstd{23.692}{1.472}
& \meanstd{0.763}{0.041}\\

MaskWarp-Flow
& \meanstd{2.790}{0.411}
& \rankone{\meanstd{0.912}{0.042}}
& \meanstd{0.110}{0.024}
& \meanstd{0.114}{0.025}
& \meanstd{0.119}{0.031}
& \meanstd{23.079}{1.627}
& \meanstd{0.808}{0.043}
& \meanstd{1.826}{0.361}
& \meanstd{0.103}{0.026}
& \ranktwo{\meanstd{23.727}{1.438}}
& \meanstd{0.762}{0.039}\\

MaskWarp-NN+OracleBG
& \meanstd{2.179}{0.376}
& \meanstd{0.872}{0.049}
& \ranktwo{\meanstd{0.042}{0.019}}
& \ranktwo{\meanstd{0.038}{0.018}}
& \ranktwo{\meanstd{0.098}{0.024}}
& \meanstd{25.972}{1.351}
& \ranktwo{\meanstd{0.901}{0.029}}
& \ranktwo{\meanstd{1.081}{0.284}}
& \ranktwo{\meanstd{0.095}{0.024}}
& \meanstd{23.304}{1.316}
& \rankone{\meanstd{0.810}{0.032}}\\

MaskWarp-Flow+OracleBG
& \rankone{\meanstd{2.085}{0.362}}
& \meanstd{0.877}{0.047}
& \rankone{\meanstd{0.039}{0.018}}
& \rankone{\meanstd{0.035}{0.017}}
& \meanstd{0.099}{0.023}
& \ranktwo{\meanstd{25.973}{1.328}}
& \ranktwo{\meanstd{0.901}{0.028}}
& \ranktwo{\meanstd{1.081}{0.271}}
& \meanstd{0.100}{0.025}
& \meanstd{23.316}{1.287}
& \rankone{\meanstd{0.810}{0.031}}\\

\midrule

\method
& \ranktwo{\meanstd{2.099}{0.355}}
& \ranktwo{\meanstd{0.902}{0.061}}
& \meanstd{0.043}{0.008}
& \meanstd{0.040}{0.008}
& \rankone{\meanstd{0.088}{0.005}}
& \rankone{\meanstd{28.892}{0.991}}
& \rankone{\meanstd{0.902}{0.035}}
& \rankone{\meanstd{0.891}{0.017}}
& \rankone{\meanstd{0.089}{0.015}}
& \rankone{\meanstd{28.382}{0.598}}
& \ranktwo{\meanstd{0.798}{0.110}}\\

\bottomrule
\end{tabular}}
\end{table*}

\paragraph{Compositional comparison.}
In \Cref{tab:compositing_clean_dispersion}, MaskWarp-Flow attains the highest mean tIoU
(0.912), while MaskWarp-Flow+OracleBG has the lowest mean Warp MAE, onset error, and
duration error (2.085, 0.039, and 0.035).  \method is close in timing, with 2.099 Warp MAE,
0.902 tIoU, and onset/duration errors of 0.043/0.040.  The four compositional baselines have
Warp-MAE standard deviations of 0.362--0.428 frames and tIoU standard deviations of
0.042--0.061; the corresponding values for \method are 0.355 and 0.061.  These close means
should therefore be read as aggregate performance rather than a strict ordering on every
example.  For visual fidelity, \method achieves the best mean Context LPIPS (0.088),
Context PSNR (28.892), and Context flicker (0.891), as well as the best mean Event LPIPS
(0.089) and Event PSNR (28.382).  The dispersion statistics expose the per-example
variation while retaining \method's visual-fidelity advantage over direct composition.

\begin{table}[t]
\centering
\captionsetup{justification=raggedright,singlelinecheck=false}
\caption{Per-example dispersion for the imperfect-mask summary in
Table~\ref{tab:local_mask}.  Each entry reports the mean $\pm$ sample standard deviation across
80 per-pair averages, each formed from the four imperfect-mask conditions.}
\vspace{-3mm}
\label{tab:local_mask_dispersion}
\scriptsize
\setlength{\tabcolsep}{2.4pt}
\resizebox{\columnwidth}{!}{%
\begin{tabular}{@{}lcccc@{}}
\toprule
Method & W-MAE $\downarrow$ & tIoU $\uparrow$
& Context LPIPS $\downarrow$ & Event LPIPS $\downarrow$\\
\midrule

MaskWarp-NN+OracleBG
& \meanstd{4.111}{0.438}
& \ranktwo{\meanstd{0.781}{0.058}}
& \ranktwo{\meanstd{0.212}{0.031}}
& \ranktwo{\meanstd{0.236}{0.034}}\\

MaskWarp-Flow+OracleBG
& \ranktwo{\meanstd{4.012}{0.421}}
& \meanstd{0.763}{0.061}
& \meanstd{0.213}{0.030}
& \meanstd{0.239}{0.033}\\

\method
& \rankone{\meanstd{2.825}{0.397}}
& \rankone{\meanstd{0.858}{0.049}}
& \rankone{\meanstd{0.100}{0.024}}
& \rankone{\meanstd{0.186}{0.029}}\\

\bottomrule
\end{tabular}}
\end{table}

\paragraph{Imperfect-mask robustness.}
Across the per-pair four-mask averages in \Cref{tab:local_mask_dispersion}, Warp-MAE
standard deviations range from 0.397 to 0.438 frames and tIoU standard deviations range
from 0.049 to 0.061.  Despite this example-level
heterogeneity, \method has the best aggregate timing results, reducing mean Warp MAE from
4.012--4.111 to 2.825 frames and increasing mean tIoU from 0.763--0.781 to 0.858.  It also
reduces mean Context LPIPS from 0.212--0.213 to 0.100 and Event LPIPS from 0.236--0.239 to
0.186.  These results show that \method's advantage persists when the input
mask is imperfect.

\subsection{Evaluation-Metric Definitions}
\label{app:evaluation_metrics}

Let $f[n]$ be the requested output-to-input source coordinate for output frame $n$.
To recover the realized coordinate $\widehat f[n]$, we match each generated frame against
all input frames.  Matching uses mean-squared error within the temporally pooled union
$S=\bigvee_k(M_k\lor M'_k)$ of the tracked source and requested-warp event supports; we use
this support directly, without spatial dilation.  Specifically,

\begin{equation}
\begin{aligned}
d_{n,j}&=\frac{1}{|S|}\sum_{p\in S}
\left(P_n(p)-X_j(p)\right)^2,\\
j_n^*&=\arg\min_j d_{n,j}.
\end{aligned}
\end{equation}

We refine $j_n^*$ to sub-frame precision by
fitting a parabola to $d_{n,j_n^*-1}$, $d_{n,j_n^*}$, and $d_{n,j_n^*+1}$, clipping the
offset to $[-0.5,0.5]$; endpoint or ill-conditioned cases retain the integer match.
Matches are computed independently for each output frame, without a monotonicity
constraint.  With $N=81$, requested-warp error is

\begin{equation}
\operatorname{WarpMAE}
=\frac{1}{N}\sum_{n=0}^{N-1}\left|\widehat f[n]-f[n]\right|,
\end{equation}

Warp MAE is reported in frames.  For interval metrics, we convert requested and recovered
boundary locations to seconds.  Let $I'=[t'_1,t'_2]$ be the requested event interval and
$\widehat I=[\widehat t_1,\widehat t_2]$ the realized interval recovered from
$\widehat f$.  We compute

\begin{equation}
\operatorname{tIoU}=\frac{|I'\cap\widehat I|}{|I'\cup\widehat I|},\qquad
e_{\mathrm{onset}}=|\widehat t_1-t'_1|,
\end{equation}

\begin{equation}
e_{\mathrm{duration}}
=\left| (\widehat t_2-\widehat t_1)-(t'_2-t'_1)\right|.
\end{equation}
The onset and duration errors are therefore reported in seconds, while tIoU is unitless.

For appearance metrics, let $P_n$ be the prediction, $R_n$ its reference, and
$\Omega_n$ either the Context or Event evaluation region.  LPIPS is averaged over the
spatial distance map inside $\Omega$.  With masked mean-squared error

\begin{equation}
\operatorname{MSE}_{\Omega}
=\frac{\sum_{n,p}\Omega_n(p)\lVert P_n(p)-R_n(p)\rVert_2^2}
{3\sum_{n,p}\Omega_n(p)},
\end{equation}

we report

\begin{equation}
\operatorname{PSNR}_{\Omega}
=10\log_{10}\frac{255^2}{\operatorname{MSE}_{\Omega}}.
\end{equation}

SSIM is first evaluated as a local similarity map \cite{wang2004ssim} and then averaged in
the same region.  Context flicker compares temporal changes rather than raw frames:

\begin{equation}
\begin{aligned}
\operatorname{Flicker}_{\mathrm{ctx}}
&=\operatorname*{mean}_{n,p\in\Omega_{\mathrm{ctx}}}\\
&\quad\left|\,|P_{n+1}(p)-P_n(p)|
-|R_{n+1}(p)-R_n(p)|\,\right|.
\end{aligned}
\end{equation}

For \textsc{EventRetime-Syn}, $R$ is the paired target for both Context and Event
metrics.  For \textsc{EventRetime-Real}, $R$ is the captured input at the same timestamp
and is used only for Context preservation.  Event LPIPS, PSNR, and SSIM require a paired
target and are therefore undefined on \textsc{EventRetime-Real}.

\subsection{Prompt- and Motion-Control Baseline Protocol}
\label{app:prompt_protocol}

For each prompt-based editing model, the evaluation protocol maps the event description and Participant
label, together with source interval $[\tau_1,\tau_2]$ and target interval
$[\tau'_1,\tau'_2]$, to a common prompt.  The default ``full'' template states the observed event, its Participant,
the source and target windows in seconds, the implied speed ratio, the onset displacement,
and explicit preservation constraints.  For example, one evaluated request produced the
following prompt verbatim:

\begin{quote}
\small
In this video, the remote shifts from being hand-supported to resting across the child's
legs without her right hand on it. This event involves the remote control and currently
happens from 1.29s to 1.83s. Retime this event so that it happens from 1.16s to 1.54s
instead: the motion of the remote control during the event should play 1.42x faster and
start 0.13 seconds earlier, while the video before and after the event is shifted
accordingly without changing its speed. Only the timing changes: keep the appearance,
position, and identity of the remote control, the background, the lighting, and the camera
motion exactly as in the input video. Do not add, remove, or restyle any object.
\end{quote}

All six prompt-based editing models receive this text and the input video through their native
editing interfaces, without our continuous correspondence channels. As a motion-control representative, we additionally adapt the training-free
TTM~\cite{ttm} to our protocol.  MotionV2V~\cite{burgert2026motionv2v} and
Edit-by-Track~\cite{lee2026editbytrack} are also potentially applicable, but no public
implementation was available for reproduction at evaluation time.  Since TTM expects an
image and a crude motion signal, we condition it on the source first frame and reuse the
MaskWarp-Flow retimed layer as the crude animation.

\subsection{Full Matched-Data and Correspondence Ablations}

\Cref{tab:full_ablations} expands the matched-data and encoding ablations summarized in
Table~\ref{tab:matched_ablation}.

\begin{table*}[t]
\centering
\caption{Full ablation results.  (a--b) Matched-data comparison on
\textsc{EventRetime-Syn} and \textsc{EventRetime-Real}; (c) correspondence-encoding
ablation on \textsc{EventRetime-Syn}.}
\vspace{-3mm}
\label{tab:full_ablations}
\scriptsize
\textbf{(a) Matched-data ablation on \textsc{EventRetime-Syn}.}\\[2pt]
\setlength{\tabcolsep}{2.1pt}
\resizebox{\textwidth}{!}{%
\begin{tabular}{llccccccccccc}
\toprule
&& \multicolumn{4}{c}{Retiming} & \multicolumn{4}{c}{Context} & \multicolumn{3}{c}{Event}\\
\cmidrule(lr){3-6}\cmidrule(lr){7-10}\cmidrule(lr){11-13}
Method & Control & W-MAE $\downarrow$ & tIoU $\uparrow$ & On. $\downarrow$ & Dur. $\downarrow$
& LPIPS $\downarrow$ & PSNR $\uparrow$ & SSIM $\uparrow$ & Flk. $\downarrow$
& LPIPS $\downarrow$ & PSNR $\uparrow$ & SSIM $\uparrow$\\
\midrule
VACE (zero-shot) & mask + text & 12.677 & 0.436 & 0.433 & 0.358 & 0.232 & 17.990 & 0.608 & 1.787 & 0.293 & 15.378 & 0.552\\
VACE-FT-Mask & mask only & 8.940 & 0.341 & 0.288 & 0.171 & 0.101 & 27.350 & 0.881 & 1.043 & 0.178 & 21.060 & 0.702\\
VACE-FT-Text & mask + text & 7.410 & 0.618 & 0.191 & 0.148 & 0.094 & 27.910 & 0.889 & 0.968 & 0.142 & 23.440 & 0.741\\
\method & mask + RPE & \rankone{2.099} & \rankone{0.902} & \rankone{0.043} & \rankone{0.040} & \rankone{0.088} & \rankone{28.892} & \rankone{0.902} & \rankone{0.891} & \rankone{0.089} & \rankone{28.382} & \rankone{0.798}\\
\bottomrule
\end{tabular}}
\\[7pt]
\textbf{(b) Matched-data ablation on \textsc{EventRetime-Real}.}\\[2pt]
\setlength{\tabcolsep}{1.0pt}
\resizebox{0.64\textwidth}{!}{%
\begin{tabular}{@{}llcccccccc@{}}
\toprule
&& \multicolumn{4}{c}{Retiming} & \multicolumn{4}{c}{Context}\\
\cmidrule(lr){3-6}\cmidrule(lr){7-10}
Method & Control & W-MAE $\downarrow$ & tIoU $\uparrow$ & On. $\downarrow$ & Dur. $\downarrow$
& LPIPS $\downarrow$ & PSNR $\uparrow$ & SSIM $\uparrow$ & Flk. $\downarrow$\\
\midrule
VACE (zero-shot) & mask + text & 14.381 & 0.407 & 0.492 & 0.371 & 0.164 & 20.842 & 0.724 & 1.612\\
VACE-FT-Mask & mask only & 9.860 & 0.352 & 0.331 & 0.194 & 0.104 & 26.110 & 0.869 & 1.212\\
VACE-FT-Text & mask + text & 8.130 & 0.574 & 0.213 & 0.163 & 0.096 & 27.320 & 0.882 & 1.147\\
\method & mask + RPE & \rankone{2.372} & \rankone{0.841} & \rankone{0.101} & \rankone{0.071} & \rankone{0.081} & \rankone{29.105} & \rankone{0.902} & \rankone{1.001}\\
\bottomrule
\end{tabular}}
\\[7pt]
\textbf{(c) Correspondence-encoding ablation on \textsc{EventRetime-Syn}.}\\[2pt]
\setlength{\tabcolsep}{2.3pt}
\resizebox{\textwidth}{!}{%
\begin{tabular}{lccccccccccc}
\toprule
& \multicolumn{4}{c}{Retiming} & \multicolumn{4}{c}{Context} & \multicolumn{3}{c}{Event}\\
\cmidrule(lr){2-5}\cmidrule(lr){6-9}\cmidrule(lr){10-12}
Encoding & W-MAE $\downarrow$ & tIoU $\uparrow$ & On. $\downarrow$ & Dur. $\downarrow$
& LPIPS $\downarrow$ & PSNR $\uparrow$ & SSIM $\uparrow$ & Flk. $\downarrow$
& LPIPS $\downarrow$ & PSNR $\uparrow$ & SSIM $\uparrow$\\
\midrule
No RPE (text) & 7.410 & 0.618 & 0.191 & 0.148 & 0.094 & 27.910 & 0.889 & 0.968 & 0.142 & 23.440 & 0.741\\
1-D displacement & 2.310 & 0.881 & 0.052 & 0.048 & 0.093 & 28.610 & 0.897 & 0.912 & 0.106 & 26.940 & 0.771\\
2-D + validity & \rankone{2.099} & \rankone{0.902} & \rankone{0.043} & \rankone{0.040} & \rankone{0.088} & \rankone{28.892} & \rankone{0.902} & \rankone{0.891} & \rankone{0.089} & \rankone{28.382} & \rankone{0.798}\\
\bottomrule
\end{tabular}}
\end{table*}

\subsection{Bidirectional-Supervision Ablation}
\label{app:bidirectional_supervision}

The two evaluation tracks mirror the directional training tuples.  \textsc{EventRetime-Syn}
conditions on a synthesized retimed input and targets its captured counterpart, matching
the reverse tuple
\(\mathcal T_{\leftarrow}=(V_{\mathrm{syn}},V_{\mathrm{real}},f^{-1},M)\), whereas
\textsc{EventRetime-Real} conditions on a captured clip, matching the input domain of the
forward tuple \(\mathcal T_{\rightarrow}=(V_{\mathrm{real}},V_{\mathrm{syn}},f,M)\).
We therefore expect a forward-only model to retain timing accuracy on the Real track while
inheriting the synthetic target domain of the ROSE/PISCO teacher, and a reverse-only model
to learn captured-quality outputs but suffer a captured-input domain mismatch on that track.

To isolate this effect, we train a forward-only and a reverse-only model for 20 epochs each,
with all other settings unchanged.  Each model sees one directional tuple per pair, so 20
epochs match the number of directional examples and optimizer updates used by the 10-epoch
bidirectional model, which sees both tuples per pair.

\begin{table*}[t]
\centering
\caption{Ablation of forward and reverse supervision.  Each single-direction model is
trained for 20 epochs to match the optimization budget of our 10-epoch bidirectional model.
Dark pink denotes the best result in each column.}
\vspace{-3mm}
\label{tab:bidirectional_supervision}
\scriptsize
\setlength{\tabcolsep}{4.2pt}
\resizebox{0.92\textwidth}{!}{%
\begin{tabular}{lcccccccc}
\toprule
& \multicolumn{4}{c}{\textsc{EventRetime-Syn}} &
\multicolumn{4}{c}{\textsc{EventRetime-Real}}\\
\cmidrule(lr){2-5}\cmidrule(lr){6-9}
Training direction & W-MAE $\downarrow$ & tIoU $\uparrow$ & C-LPIPS $\downarrow$ &
E-LPIPS $\downarrow$ & W-MAE $\downarrow$ & tIoU $\uparrow$ & C-LPIPS $\downarrow$ &
C-Flicker $\downarrow$\\
\midrule
Forward only & 3.280 & 0.812 & 0.112 & 0.128 & 2.680 & 0.818 & 0.104 & 1.243\\
Reverse only & 2.410 & 0.874 & 0.094 & 0.101 & 4.150 & 0.724 & 0.098 & 1.096\\
Bidirectional (ours) & \rankone{2.099} & \rankone{0.902} & \rankone{0.088} &
\rankone{0.089} & \rankone{2.372} & \rankone{0.841} & \rankone{0.081} &
\rankone{1.001}\\
\bottomrule
\end{tabular}}
\end{table*}

The single-direction results exhibit the predicted cross-track degradation.  On
\textsc{EventRetime-Syn}, reverse-only improves over forward-only from 3.280 to 2.410
W-MAE and from 0.812 to 0.874 tIoU, while reducing Context/Event LPIPS from
0.112/0.128 to 0.094/0.101, consistent with matching both the synthesized-input and
captured-output domains.  On \textsc{EventRetime-Real}, forward-only instead has much
better timing than reverse-only (2.680 vs.\ 4.150 W-MAE and 0.818 vs.\ 0.724 tIoU) because
its captured input domain matches evaluation.  Reverse-only retains better Context fidelity
and temporal stability (0.098 C-LPIPS and 1.096 C-Flicker, versus 0.104 and 1.243), consistent
with its captured-output supervision.  Bidirectional training covers both domains and
achieves the best value in all eight columns, combining 2.372 W-MAE and 0.841 tIoU on the
Real track with 0.081 C-LPIPS and 1.001 C-Flicker.

\subsection{Additional Mask-Robustness Results}
\label{app:mask_robustness}

\Cref{tab:local_mask_full} reports the per-condition results underlying the direct comparison
between hard local composition and the proposed timing-conditioned model summarized in
Table~\ref{tab:local_mask}.

% \begin{figure*}[p]
% \centering
% \includegraphics[width=\textwidth]{figs/mask_noise_radars.pdf}
% \caption{Mask-noise robustness on \textsc{EventRetime-Syn}.  Each panel corresponds to one
% received-mask condition and displays all eleven evaluation metrics.  Per-metric global
% min--max normalization is computed jointly over every method and mask condition; metric
% directions are aligned so that farther outward is always better.}
% \label{fig:mask_noise_radars}
% \end{figure*}

\begin{table*}[p]
\centering
\caption{Full mask-noise comparison on \textsc{EventRetime-Syn}.  All methods receive the
listed mask, while evaluation uses the precise mask.  Dark and light pink denote the
first- and second-ranked values within each mask condition, respectively.}
\vspace{-3mm}
\label{tab:local_mask_full}
\scriptsize
\setlength{\tabcolsep}{2.1pt}
\resizebox{\textwidth}{!}{%
\begin{tabular}{llccccccccccc}
\toprule
&& \multicolumn{4}{c}{Retiming} & \multicolumn{4}{c}{Context} & \multicolumn{3}{c}{Event}\\
\cmidrule(lr){3-6}\cmidrule(lr){7-10}\cmidrule(lr){11-13}
Mask & Method & Warp MAE $\downarrow$ & tIoU $\uparrow$ & Onset $\downarrow$ & Duration $\downarrow$
& LPIPS $\downarrow$ & PSNR $\uparrow$ & SSIM $\uparrow$ & Flicker $\downarrow$
& LPIPS $\downarrow$ & PSNR $\uparrow$ & SSIM $\uparrow$\\
\midrule
Precise & MaskWarp-NN+OracleBG & 2.179 & 0.872 & \ranktwo{0.042} & \ranktwo{0.038} & \ranktwo{0.098} & 25.972 & \ranktwo{0.901} & \ranktwo{1.081} & \ranktwo{0.095} & 23.304 & \rankone{0.810}\\
& MaskWarp-Flow+OracleBG & \rankone{2.085} & \ranktwo{0.877} & \rankone{0.039} & \rankone{0.035} & 0.099 & \ranktwo{25.973} & \ranktwo{0.901} & \ranktwo{1.081} & 0.100 & \ranktwo{23.316} & \rankone{0.810}\\
& \method & \ranktwo{2.099} & \rankone{0.902} & 0.043 & 0.040 & \rankone{0.088} & \rankone{28.892} & \rankone{0.902} & \rankone{0.891} & \rankone{0.089} & \rankone{28.382} & \ranktwo{0.798}\\
\addlinespace
Eroded & MaskWarp-NN+OracleBG & 7.426 & \ranktwo{0.623} & 0.106 & \ranktwo{0.216} & \ranktwo{0.207} & \ranktwo{25.972} & \ranktwo{0.907} & \ranktwo{1.085} & \ranktwo{0.389} & 14.188 & \ranktwo{0.705}\\
& MaskWarp-Flow+OracleBG & \ranktwo{7.398} & 0.622 & \ranktwo{0.105} & 0.217 & \ranktwo{0.207} & \ranktwo{25.972} & \ranktwo{0.907} & \ranktwo{1.085} & 0.392 & \ranktwo{14.189} & \ranktwo{0.705}\\
& \method & \rankone{3.661} & \rankone{0.857} & \rankone{0.063} & \rankone{0.078} & \rankone{0.101} & \rankone{28.996} & \rankone{0.909} & \rankone{0.865} & \rankone{0.187} & \rankone{28.655} & \rankone{0.790}\\
\addlinespace
Dilated & MaskWarp-NN+OracleBG & 2.948 & \ranktwo{0.711} & \ranktwo{0.041} & 0.058 & \ranktwo{0.196} & 25.714 & \ranktwo{0.900} & 1.147 & \rankone{0.186} & 23.693 & \rankone{0.877}\\
& MaskWarp-Flow+OracleBG & \ranktwo{2.807} & \ranktwo{0.711} & \rankone{0.039} & \ranktwo{0.056} & 0.198 & \ranktwo{25.719} & \ranktwo{0.900} & \ranktwo{1.144} & \ranktwo{0.190} & \ranktwo{23.727} & \rankone{0.877}\\
& \method & \rankone{2.650} & \rankone{0.849} & \rankone{0.039} & \rankone{0.044} & \rankone{0.095} & \rankone{27.850} & \rankone{0.904} & \rankone{0.892} & 0.195 & \rankone{27.811} & \ranktwo{0.803}\\
\addlinespace
Bounding box & MaskWarp-NN+OracleBG & 2.946 & \ranktwo{0.901} & 0.056 & \ranktwo{0.050} & \ranktwo{0.220} & 24.680 & 0.875 & 1.340 & \ranktwo{0.186} & 23.685 & \rankone{0.834}\\
& MaskWarp-Flow+OracleBG & \rankone{2.805} & \ranktwo{0.901} & \ranktwo{0.043} & 0.058 & 0.222 & \ranktwo{24.695} & \ranktwo{0.876} & \ranktwo{1.326} & 0.190 & \ranktwo{23.717} & \rankone{0.834}\\
& \method & \ranktwo{2.873} & \rankone{0.904} & \rankone{0.035} & \rankone{0.044} & \rankone{0.105} & \rankone{28.271} & \rankone{0.904} & \rankone{0.813} & \rankone{0.177} & \rankone{26.401} & \ranktwo{0.808}\\
\addlinespace
Ellipse & MaskWarp-NN+OracleBG & 3.122 & \rankone{0.887} & 0.047 & \ranktwo{0.095} & \ranktwo{0.223} & 24.951 & \ranktwo{0.884} & 1.269 & \rankone{0.181} & 18.271 & \ranktwo{0.805}\\
& MaskWarp-Flow+OracleBG & \ranktwo{3.036} & \ranktwo{0.876} & \ranktwo{0.046} & \ranktwo{0.095} & 0.226 & \ranktwo{24.963} & \ranktwo{0.884} & \ranktwo{1.258} & \ranktwo{0.185} & \ranktwo{18.282} & \rankone{0.806}\\
& \method & \rankone{2.116} & 0.823 & \rankone{0.039} & \rankone{0.045} & \rankone{0.098} & \rankone{27.000} & \rankone{0.900} & \rankone{0.722} & 0.186 & \rankone{27.137} & 0.793\\
\bottomrule
\end{tabular}}
\end{table*}

\subsection{Data-Annotation Configuration}

Our data-annotation pipeline samples event proposals at 4 fps,
uses 32-second windows with 4-second overlap, and applies temporal NMS at IoU 0.5.  Dense
boundary refinement samples at 8 fps and uses CLIP ViT-L/14 with three frames on each side
of a candidate boundary. Per-role GroundingDINO-base uses box/text thresholds 0.25/0.25;
CLIP crop support is thresholded at 0.20.  SAM~2.1 Hiera-Large is box-seeded at the middle
keyframe and propagated in both temporal directions. 

\subsection{Camera Screening and Counterfactual Sampling}

VGGT predicts a world-to-camera extrinsic \(E_j=[R_j\mid t_j]\) for each frame.  We use
these predictions directly, without per-video scale normalization, and compute camera
centers and adjacent-frame motion as

\begin{equation}
\begin{aligned}
C_j&=-R_j^\top t_j,\\
\theta_j&=\cos^{-1}\!\left(
\frac{\operatorname{tr}(R_j^\top R_{j+1})-1}{2}
\right),\\
d_j&=\lVert C_{j+1}-C_j\rVert_2.
\end{aligned}
\end{equation}

Videos are sampled at 2 fps and evaluated in four-frame windows.  The translation threshold
of 0.05 in Section~\ref{sec:camera} is expressed in VGGT's canonical coordinate scale, which is
anchored at the first camera and learned under its point-distance normalization; it is not
a metric distance.  Moving-camera clips are rerendered relative to the event's first-frame
camera before teacher synthesis.

The sampler draws one retiming per event.  It samples \(\alpha\) from a truncated
log-normal distribution within \([0.5,2.0]\) and the target onset from a truncated normal
distribution subject to
\(0\leq\tau'_{\mathrm{start}}<\tau'_{\mathrm{end}}<N\).

\subsection{Training and Inference Configuration}

Wan's VAE maps an \(N=4k+1\)-frame clip to \(k+1\) latent time steps.  For latent index
\(j\), we evaluate the correspondence at output-frame coordinate \(p_0=0\) and
\(p_j=\min(N-1,4j-1.5)\) for \(j>0\). Training clips contain 81 frames at \(832\times480\).  Optimization uses AdamW with
learning rate \(10^{-5}\), weight decay 0.01, gradient clipping at 1.0, and batch size of 64. Models are trained for 10 epochs.  Our reported inference uses 50 denoising steps, CFG scale 1.0, sigma shift 5.0,
and seed 0, and outputs 81 frames at \(832\times480\).  Baselines follow their evaluated
inference configurations.

\begin{table}[H]
\centering
\captionsetup{justification=raggedright,singlelinecheck=false}
\caption{Inference efficiency for one 81-frame, $832\times480$ edit.  Time is the median
wall-clock cost; VRAM is peak allocated memory.}
\vspace{-2.5mm}
\label{tab:inference_efficiency_full}
\scriptsize
\setlength{\tabcolsep}{4.0pt}
\renewcommand{\arraystretch}{0.84}
\begin{tabular}{@{}lrr@{}}
\toprule
Method & Seconds/edit $\downarrow$ & Peak VRAM (GB) $\downarrow$\\
\midrule
MaskWarp-Flow & 12.0 & --\\
JoyAI-Video-Edit~\cite{xiao2026joyai} & 10.5 & 53.7\\
Kiwi-Edit~\cite{lin2026kiwiedit} & 23.5 & 22.7\\
Lucy-Edit~\cite{decart2025lucyedit} & 38.2 & 32.2\\
VACE~\cite{jiang2025vace} & 274.1 & 89.0\\
Editto~\cite{bai2026editto} & 614.1 & --\\
UniVideo~\cite{wei2026univideo} & 1439.2 & --\\
MaskWarp-Flow+TTM~\cite{ttm} & 399.0 & 74.0\\
\method & 274.1 & 89.0\\
\bottomrule
\end{tabular}
\renewcommand{\arraystretch}{1}
\vspace{0.5mm}

\parbox{0.96\columnwidth}{\scriptsize \emph{Note.} \texttt{--} denotes CPU/negligible GPU
allocation for analytic synthesis or unavailable peak-memory logging.}
\end{table}

\method requires 274.1 seconds and 89.0 GB of peak VRAM per edit.  Its inference cost is
comparable to diffusion editors built on similarly large video backbones, while remaining
higher than analytic composition.  The \texttt{--} entries denote CPU/negligible GPU use
for MaskWarp-Flow or unavailable peak-memory logging for Editto and UniVideo.  Step
distillation and lightweight model variants are natural directions for reducing this
deployment cost.

\subsection{Lightweight Web Interface}
\label{app:webui}

\begin{figure*}[p]
\centering
\begin{subfigure}[t]{0.495\textwidth}
  \centering
  \includegraphics[width=\linewidth]{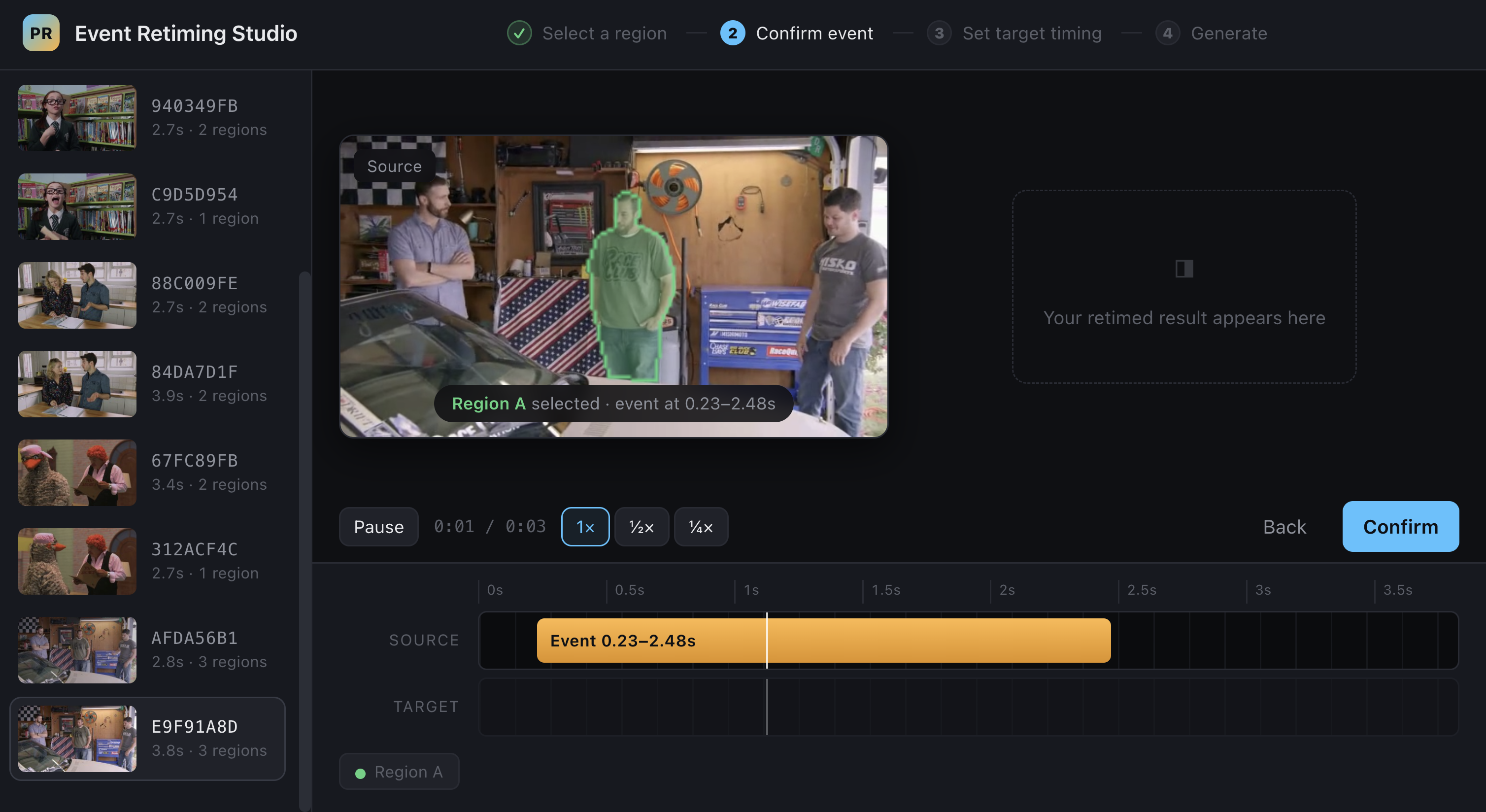}
  \caption{Confirm the selected Participant and its source event interval.}
  \label{fig:webui_confirm}
\end{subfigure}\hfill
\begin{subfigure}[t]{0.495\textwidth}
  \centering
  \includegraphics[width=\linewidth]{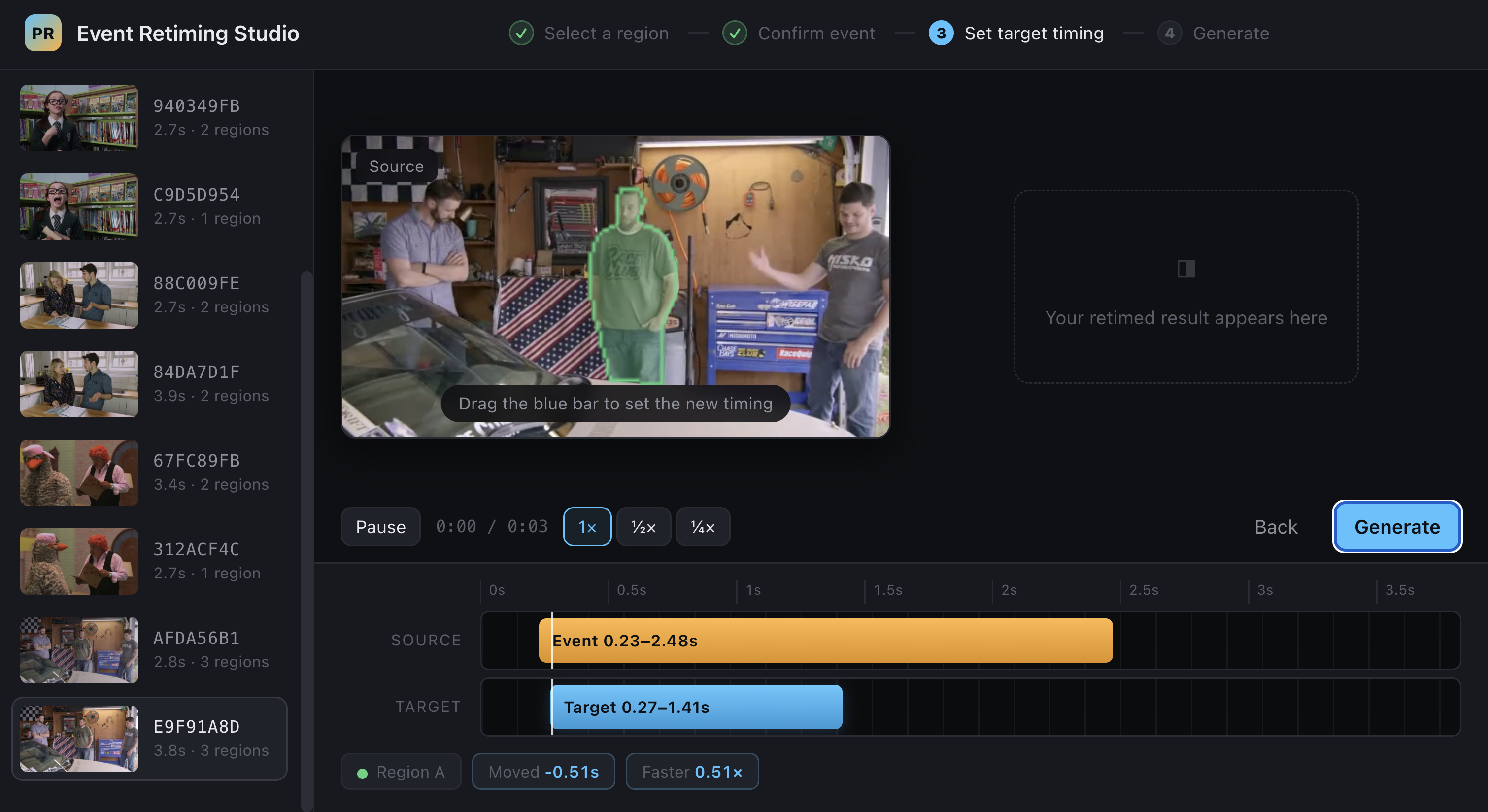}
  \caption{Set the target onset and duration on the editable timeline.}
  \label{fig:webui_timing}
\end{subfigure}

\vspace{3pt}
\begin{subfigure}[t]{0.88\textwidth}
  \centering
  \includegraphics[width=\linewidth]{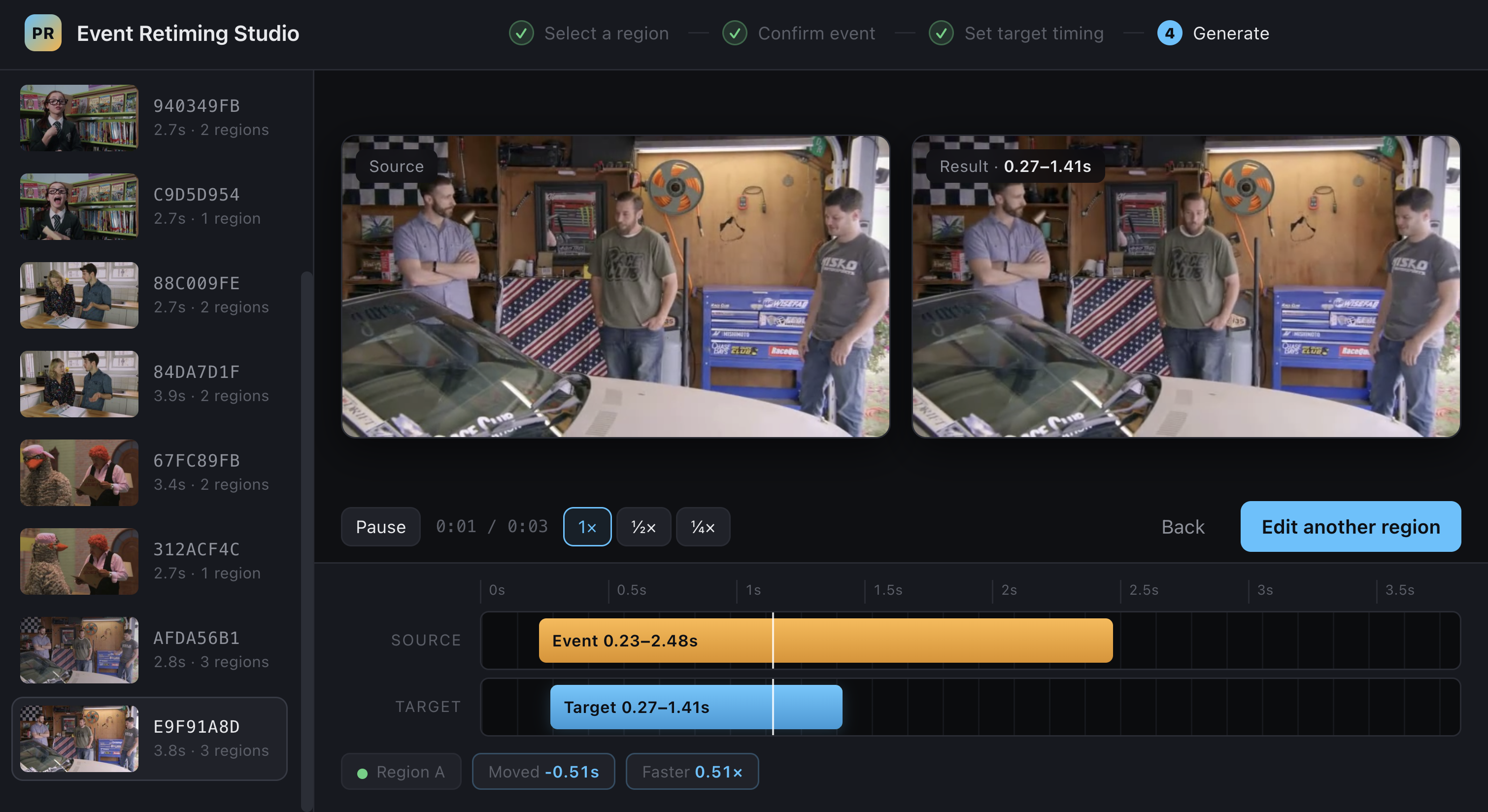}
  \caption{Inspect the generated result beside the source and continue with another region.}
  \label{fig:webui_result}
\end{subfigure}
\caption{Lightweight Web interface for \method.  The progress indicator guides the user
from region selection through event confirmation and target-time specification to
generation.  The interface provides direct temporal control while keeping the model input
and correspondence construction behind a compact interaction.}
\label{fig:webui_workflow}
\end{figure*}

We developed a lightweight browser interface that exposes \method through the four-step
workflow in \Cref{fig:webui_workflow}.  The user selects a Participant region, confirms
its source interval, and drags the target bar to set the onset and duration.  The interface
maps these inputs to the Participant mask and target interval, reports displacement and
speed, and displays the source and result side by side while retaining both timelines for
inspection and further localized edits.

\FloatBarrier

\end{document}